\pdfoutput=1
\documentclass{article}

\usepackage{iclr2027_conference,times}
\iclrfinalcopy

\usepackage[utf8]{inputenc}
\usepackage[T1]{fontenc}
\usepackage{hyperref}
\hypersetup{hidelinks}
\usepackage{url}
\usepackage{booktabs}
\usepackage{amsfonts}
\usepackage{amsmath}
\usepackage{amssymb}
\usepackage{nicefrac}
\usepackage{microtype}
\usepackage{xcolor}
\usepackage{graphicx}
\usepackage{subcaption}
\usepackage{multirow}
\usepackage{algorithm}
\usepackage{algorithmic}
\usepackage{wrapfig}
\usepackage{adjustbox}
\usepackage{enumitem}
\usepackage{float}

\newcounter{proposition}
\newcounter{corollary}

\title{BOLDFlow: Network-Level Recovery\\of fMRI Connectivity from EEG\\via Conditional Flow Matching}

\author{Andrea Protani\textsuperscript{1,2} \quad
  Riccardo Taiello\textsuperscript{1} \quad
  Paolo Cacace\textsuperscript{1,3} \\
  \bfseries Marc Molina Van Den Bosch\textsuperscript{1,2} \quad
  Miguel A. Gonzalez Ballester\textsuperscript{2,4} \quad
  Luigi Serio\textsuperscript{1} \\[6pt]
  \textsuperscript{1}CERN, European Organization for Nuclear Research, Geneva, Switzerland \\
  \textsuperscript{2}Universitat Pompeu Fabra (UPF), Barcelona, Spain \\
  \textsuperscript{3}Sapienza University of Rome, Rome, Italy \\
  \textsuperscript{4}ICREA, Barcelona, Spain \\
  \textsuperscript{}Correspondence to: \texttt{andrea.protani@cern.ch}
}

\begin{document}
\raggedbottom

\maketitle
\suppressfloats[t]

\begin{abstract}

Functional connectivity (FC) analyses operate on correlations between regional blood-oxygen-level-dependent (BOLD) signals, but estimating them requires functional magnetic resonance imaging (fMRI). Inferring fMRI-like connectivity from scalp electroencephalography (EEG) could broaden access, yet per-region regressors and joint mean-squared-error decoders collapse toward the conditional mean, discarding the residual cross-region covariance. We present BOLDFlow, which models the conditional distribution of parcellated BOLD activity using conditional flow matching with a learned EEG-conditioned source. Sampled trajectories retain the model's residual cross-region covariance, while repeated draws provide input-conditional ensemble spread without a separate uncertainty head. In subject-disjoint evaluations on two simultaneous in-scanner EEG--fMRI datasets spanning rest and sleep, BOLDFlow improves measured-FC recovery (NeuroBOLT: $0.428$ to $0.584$; OpenNeuroSleep: $0.340$ to $0.528$) and temporal correlation ($0.272$ to $0.326$ and $0.151$ to $0.212$, respectively), and scales to output parcellations with 512 components. The recovered connectomes retain individual-specific and community structure, while ensemble spread attains nominal coverage after single-parameter recalibration.

\end{abstract}

\begin{figure}[t]
    \centering
    \includegraphics[width=\textwidth]{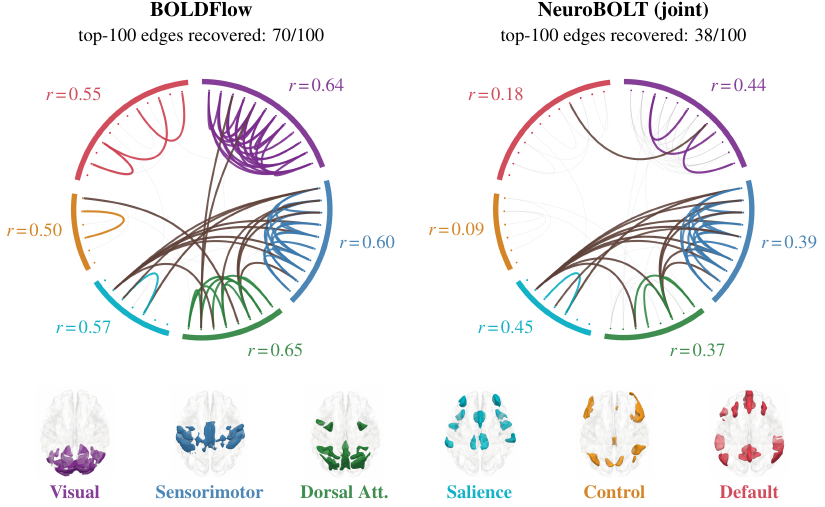}
    \caption{\textbf{Functional-connectivity recovery: BOLDFlow vs.\ NeuroBOLT (joint-output adaptation of~\citealp{neurobolt}).} Connectograms show the $K{=}100$ strongest ground-truth connections ($\approx5\%$ edge density) on the full 64-component Fisher-$z$ group-average FC matrix \eqref{eq:empirical_fc} over $n{=}29$ held-out NeuroBOLT scans (5-fold CV). DiFuMo-64 components are grouped by the per-component network labels in the atlas metadata~\citep{dadi2020} into six cortical networks. Chords in a network's color join two components of that network and brown chords join different networks; both lie in the method's own top-$K$ (\emph{recovered}), whereas faint grey chords are \emph{missed}. Per-network $r$ is the Pearson correlation between upper-triangular entries of the group-average ground-truth and predicted FC, restricted to edges with at least one endpoint in the network. Full protocol in Appendix~\ref{app:results:fc_recovery}.}
    \label{fig:fc_recovery}
\end{figure}

\section{Introduction}
\label{sec:intro}

Functional magnetic resonance imaging (fMRI) remains the dominant non-invasive window into spatially resolved brain dynamics~\citep{logothetis2001}, yet scanner cost, motion constraints, and incompatibility with some implants limit access to this view of brain activity. These constraints motivate recovering fMRI-related information from electroencephalography (EEG), an inexpensive, portable complement with millisecond temporal resolution. Decades of simultaneous EEG-fMRI studies have established structured, region-specific correlations between EEG spectral power and the blood-oxygen-level-dependent (BOLD) signal~\citep{goldman2002,laufs2003}. These relationships are consistent with BOLD's sensitivity to local field potentials~\citep{logothetis2001} and with the distinctive electrophysiological signatures of canonical resting-state networks~\citep{mantini2007}. These findings support predicting regional BOLD from EEG to recover measured-fMRI connectivity.

Clinical and cognitive neuroimaging increasingly examines brain function through networks of interacting regions, characterized by functional connectivity (FC) between regional BOLD time courses. FC patterns stratify depression into neurophysiological biotypes~\citep{drysdale2017depression}, identify individuals across sessions~\citep{finn2015fingerprint}, and organise cognition and behaviour at population scale~\citep{smith2015axis}. Neurodegenerative, psychiatric, and neuro-oncological conditions are likewise studied as \emph{network disorders}~\citep{xia2018dimensions,fornito2015connectomic}. For EEG-derived predictions to support these analyses, they must preserve the relationships between regional signals as well as their individual time courses. Predicting parcellated BOLD places the reconstructed signals in the same regional representation used for FC estimation, regional statistics, and community analysis.

Regional EEG-to-fMRI methods include separate regressors for individual targets~\citep{meirhasson2014,neurobolt}. Under squared-error training, these regressors and joint decoders share the conditional mean as their population optimum. Such mean predictions suppress residual cross-ROI covariance (Prop.~\ref{prop:mse_covariance}, Section~\ref{sec:method}), creating a mismatch between a pointwise reconstruction objective and the network relationships we seek to recover. The information available to the predictor also depends on its temporal context: typical configurations combine fewer than $100$ regions of interest (ROIs) with short EEG windows, including 16-second windows in NeuroBOLT~\citep{neurobolt}, whereas longer contexts can capture additional hemodynamic information~\citep{glover1999}. Longer EEG contexts and joint distributional prediction address these temporal and spatial aspects of connectivity recovery.

We introduce BOLDFlow,\footnote{Code: \url{https://github.com/Prot10/boldflow}.} which models the conditional distribution of regional BOLD activity given EEG. BOLDFlow encodes EEG using REVE~\citep{elouahidi2025reve}, an EEG foundation model pretrained on over 60{,}000 hours of EEG, together with a multi-scale spectral module. The resulting representation conditions a flow decoder trained with conditional flow matching (CFM)~\citep{lipman2023,tong2024} to transport samples from a learned EEG-conditioned Gaussian source supervised under $\beta$-NLL~\citep{seitzer2022}. Jointly sampled regional trajectories carry the model's mean and residual covariance into FC estimation, whereas averaging those trajectories progressively attenuates the residual contribution (Proposition~\ref{prop:mse_covariance} and Corollary~\ref{cor:sampled_fc}). Repeated draws from the same model also provide input-conditional ensemble spread for uncertainty quantification (UQ).

On two simultaneous EEG--fMRI datasets spanning rest and sleep, BOLDFlow improves FC recovery and temporal reconstruction over the compared baselines. Our sampling analysis shows that individual sampled trajectories agree more closely with measured FC than ensemble-mean predictions from the same trained model. Constant-input, subject-pairing, and temporal-alignment controls assess the dependence of FC recovery on the supplied EEG beyond shared population structure. We also evaluate ensemble spread through calibration, error ranking, and FC-edge selection, with comparisons to last-layer Laplace~\citep{daxberger2021laplace} and an error predictor~\citep{bramlage2025iocue}.

Our contributions are:
\begin{enumerate}
    \item \textbf{Joint BOLD prediction for connectivity recovery.} We introduce BOLDFlow, a conditional flow-matching model with a learned EEG-conditioned source that generates regional BOLD trajectories jointly for FC estimation.
    \item \textbf{Covariance analysis of connectivity readouts.} We characterize residual covariance loss under conditional-mean prediction and ensemble averaging. At a fixed checkpoint, sampled trajectories yield higher FC agreement than ensemble-mean predictions.
    \item \textbf{Network recovery across rest and sleep.} BOLDFlow raises FC Corr from $0.428$ to $\mathbf{0.584}$ on NeuroBOLT and from $0.340$ to $\mathbf{0.528}$ on OpenNeuroSleep, alongside improved temporal reconstruction. Input controls and community analyses assess EEG specificity and recovery of network structure.
\end{enumerate}

\section{Related Work}
\label{sec:related}

\paragraph{EEG-to-fMRI synthesis.}
Early computational approaches used hand-crafted EEG features and region-specific regressors~\citep{meirhasson2014}, followed by CNN-based neural transcoding~\citep{liu2019transcoding} and attention over electrode relationships for volumetric synthesis~\citep{calhas2023}. A strong parcellated baseline is NeuroBOLT~\citep{neurobolt}, which combines a pretrained LaBraM encoder~\citep{jiang2024labram} with multi-scale spectral features for resting-state synthesis. UnEBOLT~\citep{li2026unebolt} replaces its per-region models with a single model for all regions. Alongside these regional models, NT-ViT~\citep{lanzino2024} reconstructs fMRI volumes, while CATD~\citep{yao2025} generates cortical surface maps and evaluates both spatial and temporal fidelity. The parcellated baselines motivate our comparison of pointwise regression with distributional decoding, and of the standard 16-second context with longer EEG windows.

\paragraph{Conditional flow matching.}
Flow matching~\citep{lipman2023} provides a simulation-free framework for training continuous normalising flows, with efficiency improvements via mini-batch optimal-transport couplings~\citep{tong2024,pooladian2023}. AdaLN-Zero conditioning from the Diffusion Transformer~\citep{peebles2023dit} and its feature-wise-modulation precursors~\citep{perez2018film} are our conditioning template. Flow matching has been applied to biomolecular and physiological signals~\citep{bose2024foldflow,flowecg2025}. Condition-specific anchors~\citep{issachar2025conditional} and Gaussian-process sources~\citep{kollovieh2025tsflow} establish informative source distributions as a generative-modeling design choice. BOLDFlow studies an EEG-conditioned diagonal Gaussian source with auxiliary $\beta$-NLL supervision and joint regional transport for connectivity recovery. Its evaluation connects source and velocity ablations to a fixed-checkpoint comparison of sampled-trajectory and ensemble-mean FC. This comparison examines how the readout exposes the learned distribution's covariance, while input controls assess EEG specificity and repeated draws support uncertainty estimation.

\paragraph{Uncertainty quantification.}
Most EEG-to-fMRI methods provide only point predictions. UQ methods such as MC-Dropout~\citep{gal2016dropout} and deep ensembles~\citep{lakshminarayanan2017} provide comparison points, while heteroscedastic output heads can alter the mean through mean-variance coupling~\citep{stirn2023faithful}. BOLDFlow's distributional prior, the same architectural element that supplies the sampled trajectories used for FC recovery (Section~\ref{sec:method}), regularizes the source toward input-conditional target moments, supervised by $\beta$-NLL~\citep{seitzer2022} which modifies variance-dependent loss weighting; multi-sample inference reuses this element as a step toward native UQ (Section~\ref{sec:experiments:uq}). An extended discussion of all three lineages, with additional citations and historical context, is in Appendix~\ref{app:extended_related}.

\section{Method}
\label{sec:method}

\paragraph{Problem Setup.}
\label{sec:method:setup}
Let $\mathbf X\in\mathbb R^{C\times N}$ be the preprocessed EEG recording and $\{\mathbf y_t\}_{t=1}^L$ the synchronized fMRI sequence, with each volume represented by $R$ DiFuMo components~\citep{dadi2020}. For anchor TR $t$, the model receives $\mathbf x_t=\mathbf X[:,n_t-T_{\mathrm{ctx}}:n_t]$, where $n_t$ is the aligned EEG sample and $\Delta_{\mathrm{ctx}}=T_{\mathrm{ctx}}/f_s$ is the context duration. This window is chosen to cover the temporal support of the hemodynamic response~\citep{glover1999}.

The target depends on the setting: \emph{(i) sequence-to-one} predicts $\mathbf y_t\in\mathbb R^R$; \emph{(ii) sequence-to-sequence} predicts $T_{\mathrm{out}}$ consecutive volumes ending at $t$, $\mathbf y_{t-T_{\mathrm{out}}+1:t}\in\mathbb R^{T_{\mathrm{out}}\times R}$, flattened to dimension $d=T_{\mathrm{out}}R$. We write $(\mathbf x,\mathbf y)$ for a matched training pair and model $p(\mathbf y\mid\mathbf x)$ to permit repeated stochastic sampling.

\paragraph{Functional Connectivity and Conditional-Mean Prediction.}
\label{sec:method:fc}
Functional connectivity (FC) is computed over the full parcellated time series $\{\mathbf y_t\}_{t=1}^L$. Let $\bar{\mathbf y}=L^{-1}\sum_{t=1}^L\mathbf y_t$ denote the temporal mean. The empirical BOLD covariance and its correlation-normalized FC matrix \citep{friston1994functional} are defined as
\begin{equation}
    \widehat{\Sigma}_{\mathrm{BOLD}} = \frac{1}{L-1} \sum_{t=1}^L (\mathbf y_t-\bar{\mathbf y}) (\mathbf y_t-\bar{\mathbf y})^\top, \qquad \widehat{\mathbf F} = \operatorname{diag}(\widehat{\Sigma}_{\mathrm{BOLD}})^{-1/2} \widehat{\Sigma}_{\mathrm{BOLD}} \operatorname{diag}(\widehat{\Sigma}_{\mathrm{BOLD}})^{-1/2}.
    \label{eq:empirical_fc}
\end{equation}

For an $R$-dimensional BOLD vector at a generic TR, let $\mathcal E$ denote the EEG information available to its predictor. Under the joint distribution relevant to a scan, the law of total covariance gives
\begin{equation}
    \Sigma_{\mathbf y} = \mathbb E_{\mathcal E} \left[ \operatorname{Cov}(\mathbf y\mid\mathcal E) \right] + \operatorname{Cov}_{\mathcal E} \left( \mathbb E[\mathbf y\mid\mathcal E] \right) = A+B.
    \label{eq:total_covariance}
\end{equation}
Here, $B$ is the covariance of the conditional mean and $A$ is the expected conditional residual covariance. Proposition~\ref{prop:mse_covariance} identifies the covariance retained by the population MSE optimum and its corresponding FC.

\begingroup\refstepcounter{proposition}\label{prop:mse_covariance}\endgroup
\noindent\textbf{Proposition~\theproposition{} (Covariance of MSE-optimal point predictors).}
\emph{Let $\mathbb E\|\mathbf y\|^2<\infty$ and let $f^\star$ minimize population MSE over square-integrable predictors. With $A,B$ as in~\eqref{eq:total_covariance}, define the correlation-normalised forms $\tilde B = \mathrm{diag}(B)^{-1/2} B\,\mathrm{diag}(B)^{-1/2}$ and $\tilde C = \mathrm{diag}(A+B)^{-1/2}(A+B)\,\mathrm{diag}(A+B)^{-1/2}$. Assume positive diagonal entries in $B$ and non-zero variance in each upper-triangle vector. Then:}
\begin{itemize}[leftmargin=1.5em, itemsep=1pt, topsep=1pt]
    \item[(i)] \emph{Any MSE-optimal point predictor satisfies $f^\star(\mathcal E)=\mathbb E[\mathbf y\mid\mathcal E]$~\citep{bishop2006prml} and $\operatorname{Cov}(f^\star(\mathcal E))=B$, so $A$ is absent from the predictor's covariance.}
    \item[(ii)] \emph{Its FC is $\tilde B$, and $\rho_{\mathrm{CM}} := \mathrm{Corr}(\operatorname{vec}_{\triangle}\tilde B,\, \operatorname{vec}_{\triangle}\tilde C)$ measures its similarity to measured-BOLD population FC. This similarity equals one exactly when the two upper-triangle vectors are related by a positive affine transformation.}
\end{itemize}

The proof is given in Appendix~\ref{app:expressivity}. Per-ROI and joint MSE regression share the conditional mean as their population target. For connectivity recovery, BOLDFlow models $p(\mathbf y\mid\mathbf x)$ and constructs regional trajectories by joint sampling. The learned source supplies input-dependent starting moments, the velocity field couples regional outputs, and the trajectory readout retains the model's residual variation. The next sections specify these three parts of the method; FC is evaluated within each held-out scan.

\paragraph{Learned-Source Conditional Flow Matching.}
\label{sec:method:flow}
To model $p(\mathbf{y} \mid \mathbf{x})$, we adopt the flow-matching framework~\citep{lipman2023}. An encoder maps the EEG window to a conditioning vector $\mathbf{c} = \operatorname{Enc}(\mathbf{x})$, and a prior head then produces the parameters of an input-dependent Gaussian source
\begin{equation}
    q_\phi(\mathbf z_0\mid\mathbf c) = \mathcal N \left( \boldsymbol{\mu}_\phi(\mathbf c), \operatorname{diag} \boldsymbol{\sigma}_\phi^2(\mathbf c) \right).
    \label{eq:learned_source}
\end{equation}

During training, we draw $\mathbf z_0 \sim q_\phi(\cdot\mid\mathbf c)$ and a flow time $\tau \sim \mathcal U[0,1]$, then define the straight-line probability path $\mathbf z_\tau = (1-\tau)\mathbf z_0 + \tau\mathbf y$ with velocity $\mathbf u_\tau = \mathbf y - \mathbf z_0$. The velocity network $\mathbf{v}_\theta$ is trained via the conditional flow-matching (CFM) objective
\begin{equation}
    \mathcal L_{\mathrm{CFM}}(\Omega) = \mathbb E \left[ \left\| \mathbf v_\theta(\mathbf z_\tau,\tau\mid\mathbf c) - \mathbf u_\tau \right\|_2^2 \right].
    \label{eq:cfm_loss}
\end{equation}
At inference, we sample $\mathbf z_0$ and integrate the ODE $d\mathbf z_\tau/d\tau = \mathbf v_\theta(\mathbf z_\tau,\tau\mid\mathbf c)$ over $\tau \in [0,1]$ using 50 Euler steps. The terminal state $\mathbf z_1$ gives a stochastic BOLD prediction $\hat{\mathbf{y}}$, and different source draws for the same $\mathbf x$ define the model's predictive distribution $\hat p_\Omega(\cdot \mid \mathbf x)$, where $\Omega$ collects the encoder, prior, and velocity parameters.

\paragraph{Training Objectives and Source Anchoring.}
\label{sec:method:losses}
To regularize the source mean and diagonal covariance toward input-conditional target moments, we use the $\beta$-NLL objective~\citep{seitzer2022}. For target dimension $d$ and $\beta=0.5$, the prior objective is
\begin{equation}
    \mathcal L_{\mathrm{prior}} = \mathbb E \left[ \frac{1}{2} \sum_{j=1}^{d} \operatorname{sg} \left( \sigma_{\phi,j}^{2\beta}(\mathbf c) \right) \left( \frac{(y_j-\mu_{\phi,j}(\mathbf c))^2}{\sigma_{\phi,j}^2(\mathbf c)} + \log \sigma_{\phi,j}^2(\mathbf c) \right) \right].
    \label{eq:prior_loss}
\end{equation}
Here, $\operatorname{sg}(\cdot)$ stops gradients through the variance-dependent weight while the Gaussian NLL term updates the mean and variance. In isolation and under sufficient capacity, the estimating equations target $\boldsymbol\mu_\phi(\mathbf c)=\mathbb E[\mathbf y\mid\mathbf c]$ and $\boldsymbol\sigma_\phi^2(\mathbf c)=\mathbb E[(\mathbf y-\boldsymbol\mu_\phi(\mathbf c))^2\mid\mathbf c]$. During joint training, the flow objective also updates the source through reparameterized samples, aligning source learning with the transport task. The joint velocity field produces cross-ROI dependencies during integration.

The full training objective is $\mathcal{L}(\Omega) = \mathcal L_{\mathrm{CFM}} + \lambda\mathcal L_{\mathrm{prior}}$.

\paragraph{Functional Connectivity from Stochastic Predictions.}
\label{sec:method:sampled_fc}
To construct a sampled trajectory, we draw one output block per anchor and average the predictions covering each TR, as defined in Eq.~\eqref{eq:seq2seq_agg}. Writing $\mathcal E$ for the collection of EEG windows contributing to a given TR, the covariance of its aggregated prediction decomposes as
\[
    \Sigma_{\Omega} = \mathbb E_{\mathcal E}\!\left[\operatorname{Cov}_{\Omega}(\hat{\mathbf y}\mid\mathcal E)\right]
    +\operatorname{Cov}_{\mathcal E}\!\left(\mathbb E_{\Omega}[\hat{\mathbf y}\mid\mathcal E]\right)
    = A_\Omega+B_\Omega.
\]
Computing FC from this trajectory gives \emph{sampled-trajectory FC}, the readout behind all results in Table~\ref{tab:main_comparison} ($M=1$). The two averaging steps act at different levels: averaging overlapping blocks combines neighboring anchors within one trajectory, whereas averaging independent trajectories repeats the full procedure $M$ times with fresh source draws and averages the results before computing FC, which gives \emph{ensemble-mean FC}.

\begingroup\refstepcounter{corollary}\label{cor:sampled_fc}\endgroup
\noindent\textbf{Corollary~\thecorollary{} (Sampled-trajectory FC vs ensemble-mean FC).}
\emph{A sampled prediction has covariance $A_\Omega+B_\Omega$. For $M$ conditionally independent repetitions, the ensemble-mean covariance is}
\begin{equation}
    \operatorname{Cov}(\bar{\mathbf y}_{t,M})=B_\Omega+M^{-1}A_\Omega.
    \label{eq:ensemble_covariance}
\end{equation}
\emph{Under stationarity, ergodicity, and finite second moments, empirical trajectory covariances converge to these model-side quantities. If the aggregated predictions match the data's conditional first and second moments given the same $\mathcal E$, then $(A_\Omega,B_\Omega)=(A,B)$ and the sampled predictor recovers the data-side covariance.}

The proof is given in Appendix~\ref{app:expressivity}. BOLDFlow reports FC from a sampled trajectory. Repeated trajectories additionally provide pointwise spread for UQ; their mean defines a separate prediction whose residual covariance scales with $1/M$. At fixed checkpoints, trajectory averaging improves pointwise accuracy while reducing FC recovery (Appendix~\ref{app:expressivity:m_sweep}). Regional prediction intervals use the ensemble mean as their center and the spread as their width estimate (Appendix~\ref{app:uq_details}). Algorithm~\ref{alg:boldflow} summarizes training and both trajectory readouts.

\begin{figure}[t]
    \centering
    \includegraphics[width=\textwidth]{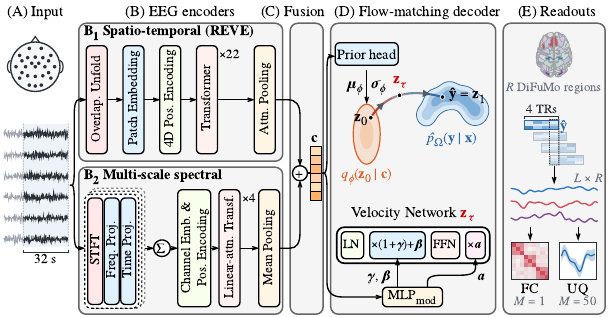}
    \caption{\textbf{BOLDFlow architecture.} (A)~A 32-s scalp-EEG window $\mathbf x\in\mathbb R^{C\times6400}$ precedes each target block. (B$_1$)~A REVE-based spatio-temporal encoder and (B$_2$)~a multi-scale spectral encoder, with STFT windows of 100 to 800 samples, each pool their tokens into a 512-dimensional vector. (C)~Additive fusion gives the EEG embedding $\mathbf c\in\mathbb R^{512}$, which conditions both the prior head and the velocity network. (D)~At inference, the prior head maps $\mathbf c$ to the Gaussian source $q_\phi(\mathbf z_0\mid\mathbf c)$ with mean $\boldsymbol\mu_\phi$ and scale $\boldsymbol\sigma_\phi$. The velocity network $\mathbf v_\theta$, conditioned on $\mathbf c$ and $\tau$ through four AdaLN-Zero blocks, transports each draw $\mathbf z_0$ to $\hat{\mathbf y}=\mathbf z_1$ in 50 Euler steps, so repeated draws sample $\hat p_\Omega(\mathbf y\mid\mathbf x)$. Training jointly minimizes the CFM and $\beta$-NLL losses. (E)~Each draw $\hat{\mathbf y}$ spans four TRs over $R$ DiFuMo components. Blocks from consecutive anchors, shifted by one TR, are averaged where they overlap into an $L\times R$ trajectory $\hat{\mathbf Y}$. FC is computed from a single trajectory ($M=1$), whereas the mean and spread of $M=50$ trajectories provide the uncertainty estimate (UQ).}
    \label{fig:architecture}
\end{figure}

\paragraph{Architecture.}
\label{sec:method:architecture}

Figure~\ref{fig:architecture} summarizes the architecture. Dimensions and
hyperparameters are given in Appendix~\ref{app:implementation:architecture}.

\emph{Spatio-temporal stream.}
The spatio-temporal encoder follows REVE~\citep{elouahidi2025reve}, pretrained
on more than $60{,}000$ hours from $92$ datasets. It processes overlapping EEG
patches with a 4D Fourier-coordinate positional encoding~\citep{tancik2020fourier}
of the channel's 3D scalp coordinates and patch time. A transformer stack and
attention pooling produce a representation
$\mathbf h_{\mathrm{temp}}\in\mathbb R^{512}$.

\emph{Spectral stream.}
Following NeuroBOLT~\citep{neurobolt}, the spectral stream computes
multi-scale STFT magnitudes, projects each scale, sums the resulting
multi-resolution spectral embeddings, tokenises by channel, and processes the
tokens using a linear-attention transformer~\citep{katharopoulos2020}. Mean
pooling gives a spectral representation
$\mathbf h_{\mathrm{spec}}\in\mathbb R^{512}$.

\emph{Fusion.}
The two streams are combined by additive fusion,
$\mathbf c=\operatorname{GELU}(\mathbf h_{\mathrm{temp}}+\mathbf h_{\mathrm{spec}})$,
at all evaluated parcellations. Appendix~\ref{app:architecture:gated_fusion}
compares this choice with gated cross-attention fusion.

\emph{Decoder.}
The prior head uses a two-layer MLP trunk with separate mean and scale heads. The velocity field is a residual MLP with four AdaLN-Zero blocks~\citep{peebles2023dit}. EEG and sinusoidal flow-time embeddings each pass through a two-layer MLP; their sum determines each block's scale, shift, and residual gate in Eq.~\eqref{eq:adaln_block}. Zero-initialized modulation starts each block at the identity.

\emph{Output and aggregation.}
Sequence-to-one returns one BOLD vector; sequence-to-sequence outputs are reshaped into $T_{\mathrm{out}}$ volumes ending at the anchor. Each anchor uses an independent source draw, and the overlapping blocks are averaged into the trajectory defined above. With $T_{\mathrm{out}}=4$, this offline reconstruction can use EEG up to three TRs after a target volume. Appendix~\ref{app:results:seq2seq} analyzes how block length and EEG context affect the aggregated prediction.

\section{Experiments}
\label{sec:experiments}

The experiments follow the contributions in Section~\ref{sec:intro} in three steps. We first compare connectivity recovery with existing EEG-to-BOLD models on both datasets, together with controls for EEG specificity and parcellation. We then trace where the gain comes from, separating the encoder from the decoder and comparing decoder configurations as motivated by the covariance analysis. Finally, we assess whether repeated draws from the same model provide useful per-prediction uncertainty.

\label{sec:experiments:setup}
\emph{Datasets and baselines.}
We evaluate BOLDFlow on two simultaneous EEG--fMRI datasets spanning rest and sleep. \textbf{NeuroBOLT}~\citep{neurobolt} contains 29 resting-state scans from 22 healthy subjects, with 26 EEG channels and fMRI acquired on a 3T Philips scanner. For \textbf{OpenNeuroSleep}~\citep{gu2023eegfmri}, released as OpenNeuro ds003768, we evaluate 229 rest/sleep scans from 33 healthy subjects using 30 EEG channels, 22 shared with NeuroBOLT. Both datasets use fMRI TR${=}2.1$\,s and EEG resampled to 200\,Hz, while differing in scanner, acquisition protocol, and montage.

The comparisons include our joint-output MSE adaptation of \textbf{NeuroBOLT} and its original per-ROI formulation, denoted \textbf{NeuroBOLT$\dagger$}, as well as the unified multi-region model \textbf{UnEBOLT}~\citep{li2026unebolt}, trained with the authors' code on the same splits. To examine the contributions of the encoder and decoder, we also evaluate a NeuroBOLT-encoder/BOLDFlow-decoder hybrid (\textbf{NB enc.\ w/ BF dec.}) and MLP readouts on frozen or fine-tuned REVE embeddings (\textbf{REVE-NoFT}/\textbf{REVE-FT}). Preprocessing and baseline implementations are detailed in Appendices~\ref{app:datasets} and~\ref{app:implementation}.

\emph{Metrics.}
We use 5-fold subject-disjoint cross-validation with 3 random seeds per fold,
for 15 runs in total, and report standard deviations across runs. Prediction
accuracy is evaluated with MSE and T.~Corr, while functional-connectivity
recovery is evaluated with FC Corr. For measured and predicted regional time courses $\mathbf y_{r,1:L}$ and $\hat{\mathbf y}_{r,1:L}$, with FC matrices computed by Eq.~\eqref{eq:empirical_fc}, we report
\begin{equation*}
\begin{alignedat}{2}
    \mathrm{T.~Corr}
    &=
    \frac{1}{R}
    \sum_{r=1}^{R}
    \rho(\mathbf y_{r,1:L},\hat{\mathbf y}_{r,1:L}),
    \qquad&
    \mathrm{FC~Corr}
    &=
    \rho
    \left(
        \operatorname{vec}_{\triangle}(\widehat{\mathbf F}_{\mathrm{pred},S}),
        \operatorname{vec}_{\triangle}(\widehat{\mathbf F}_{\mathrm{data},S})
    \right).
\end{alignedat}
\end{equation*}
Here $\rho$ denotes Pearson correlation, $S$ is the evaluated component set, and
$\operatorname{vec}_{\triangle}(\cdot)$ vectorizes the off-diagonal
upper-triangular entries of a symmetric matrix. T.~Corr measures temporal
reconstruction within parcels, whereas FC Corr measures recovery of the
between-parcel correlation structure.
For DiFuMo-64, MSE and T.~Corr summarize all 64 outputs; the primary FC Corr is computed on the fixed 55-component cortical mask, applied identically to predictions and targets. FC is evaluated within scans, with group-level visualizations used to summarize network structure.

BOLDFlow's main-comparison MSE, T.~Corr, and FC Corr use the same sampled trajectory ($M=1$, Section~\ref{sec:method:sampled_fc}). Native ensemble UQ uses $M=50$ repetitions to estimate regional BOLD means and pointwise spread. We evaluate the resulting prediction intervals through calibration error and Cov@$95\%$, and uncertainty scores through their Spearman correlation with absolute residuals (Appendix~\ref{app:uq_details}).

\emph{Implementation.}
After 0.5\,Hz high-pass filtering and per-channel z-scoring, EEG is processed in 32\,s windows ending at each fMRI trigger. We use additive fusion, four-volume seq2seq outputs, and I-CFM training with objective $\mathcal L_{\mathrm{CFM}}+\lambda\mathcal L_{\mathrm{prior}}$, setting $\lambda{=}1$ and $\beta{=}0.5$~\citep{seitzer2022}. The model has $96.4$M parameters, including $70.2$M from pretrained REVE, and each training run takes approximately 2.5\,h on an A100 40\,GB GPU. Each NeuroBOLT fold reserves three validation subjects for checkpoint selection. The final configuration was developed through approximately 300 NeuroBOLT runs and then trained separately on OpenNeuroSleep, which was excluded from configuration selection. Full optimization and development details are in Appendices~\ref{app:datasets} and~\ref{app:implementation}.

\paragraph{Connectivity recovery across datasets}
\label{sec:experiments:main}

\begin{table}[t]
  \centering
  \caption{\textbf{Cross-method comparison.} Five-fold subject-disjoint CV with three seeds per fold (mean $\pm$ standard deviation across 15 runs). MSE and T.~Corr summarize the 64 output components; the primary DiFuMo-64 FC Corr uses the fixed 55-component cortical evaluation mask. NeuroBOLT (joint) is our joint-output adaptation of the original per-region method~\citep{neurobolt}; NeuroBOLT$^\dagger$ is the per-ROI comparison. UnEBOLT~\citep{li2026unebolt} is trained with the authors' code on the same splits. The hybrid uses the NeuroBOLT encoder with the BOLDFlow decoder; REVE-NoFT/-FT use MLP readouts on frozen/fine-tuned REVE. Best in \textbf{bold}.}
  \label{tab:main_comparison}
  \adjustbox{max width=\textwidth}{
  \small\renewcommand{\arraystretch}{1.12}
  \begin{tabular}{@{}lcccccc@{}}
  \toprule
  \textbf{Method} & \multicolumn{3}{c}{\textsc{NeuroBOLT}} & \multicolumn{3}{c}{\textsc{OpenNeuroSleep}} \\
  \cmidrule(lr){2-4} \cmidrule(lr){5-7}
   & MSE $\downarrow$ & T.\,Corr.\,$\uparrow$ & FC\,Corr.\,$\uparrow$ & MSE $\downarrow$ & T.\,Corr.\,$\uparrow$ & FC\,Corr.\,$\uparrow$ \\
  \midrule
  
\textbf{BOLDFlow (ours)} & 0.239$_{\pm0.002}$ & \textbf{0.326}$_{\pm0.008}$ & \textbf{0.584}$_{\pm0.017}$ & \textbf{0.255}$_{\pm0.001}$ &
  \textbf{0.212}$_{\pm0.001}$ & \textbf{0.528}$_{\pm0.017}$ \\
  
NB enc. w/ BF dec. & 0.245$_{\pm0.002}$ & 0.295$_{\pm0.012}$ & 0.550$_{\pm0.017}$ & 0.257$_{\pm0.001}$ & 0.190$_{\pm0.008}$ & 0.489$_{\pm0.020}$ \\
  
NeuroBOLT (joint) & 0.246$_{\pm0.002}$ & 0.272$_{\pm0.013}$ & 0.428$_{\pm0.014}$ & 0.260$_{\pm0.001}$ & 0.151$_{\pm0.007}$ & 0.340$_{\pm0.021}$ \\
  
NeuroBOLT$\dagger$ & 0.242$_{\pm0.002}$ & 0.284$_{\pm0.013}$ & 0.253$_{\pm0.021}$ & 0.406$_{\pm0.002}$ & 0.132$_{\pm0.005}$ & 0.232$_{\pm0.020}$ \\
  
UnEBOLT & \textbf{0.238}$_{\pm0.001}$ & 0.308$_{\pm0.009}$ & 0.418$_{\pm0.018}$ & 0.261$_{\pm0.003}$ & 0.193$_{\pm0.011}$ & 0.274$_{\pm0.027}$ \\
  
REVE-NoFT & 0.256$_{\pm0.001}$ & 0.095$_{\pm0.004}$ & 0.266$_{\pm0.016}$ & 0.265$_{\pm0.001}$ & 0.038$_{\pm0.002}$ & 0.157$_{\pm0.015}$ \\
  
REVE-FT & 0.243$_{\pm0.001}$ & 0.251$_{\pm0.011}$ & 0.354$_{\pm0.016}$ & 0.262$_{\pm0.001}$ & 0.122$_{\pm0.003}$ & 0.250$_{\pm0.025}$ \\
  \bottomrule
  \end{tabular}
  }
  \end{table}

BOLDFlow improves connectivity recovery together with regional reconstruction: it leads the compared methods on FC Corr and T.~Corr in both datasets and on MSE in \textsc{OpenNeuroSleep}, while on \textsc{NeuroBOLT} its MSE is within $0.001$ of UnEBOLT (Table~\ref{tab:main_comparison}). Relative to joint-output NeuroBOLT, FC Corr rises from $0.428$ to $\mathbf{0.584}$ on \textsc{NeuroBOLT} and from $0.340$ to $\mathbf{0.528}$ on \textsc{OpenNeuroSleep}; T.~Corr increases from $0.272$ to $0.326$ and from $0.151$ to $0.212$, respectively, alongside lower MSE. The configuration selected on NeuroBOLT therefore also improves recovery when trained on the rest/sleep dataset. A preliminary cross-dataset test, training on OpenNeuroSleep and evaluating on NeuroBOLT without fine-tuning, reaches FC Corr $0.528$ (Appendix~\ref{app:personalization}). Absolute T.~Corr values remain moderate because they average over all 64 components, including deep and non-neural compartments that scalp EEG resolves poorly: per-component T.~Corr reaches $0.41$--$0.43$ in visual and sensorimotor components but falls to $0.14$--$0.24$ in deep gray matter and cerebellum and to $0.03$ in the ventricles (Table~\ref{tab:per_roi_full}).

The group-level connectogram in Fig.~\ref{fig:fc_recovery} shows how these aggregate gains translate into recovered connections: BOLDFlow retains $70/100$ of the strongest measured edges, versus NeuroBOLT's $38/100$. Similarity spans $r{\in}[0.50,0.65]$ across all six cortical networks, including Control and Default, where NeuroBOLT reaches $0.09$ and $0.18$. The improvement thus extends across networks with different baseline recovery levels, preserving more of the strong connections that organize the measured connectome.

\emph{Downstream FC validation.}
Beyond edge agreement, subject fingerprinting across predicted scan halves reaches $\sim18.5\times$ chance for BOLDFlow, versus $\sim16\times$ for joint-MSE NeuroBOLT and $\sim15.5\times$ for its per-ROI variant (Appendix~\ref{app:qualitative:fingerprint}). Louvain community recovery also improves: agreement with measured partitions, assessed by adjusted Rand index, is $\sim2.6\times$ that of joint-MSE and $\sim4.4\times$ that of per-ROI NeuroBOLT (Appendix~\ref{app:qualitative:community}). These results connect improved FC recovery to more stable individual signatures and closer agreement with measured network organization. Adapting the decoder on one recording further improves FC recovery on the same subject's other recording in all 14 adaptation/test directions across seven subjects, with a subject-clustered interval of $[0.077,0.293]$ for the FC Corr gain (Appendix~\ref{app:personalization}).

\emph{EEG-conditioned recovery.}
\label{sec:experiments:specificity}
Retraining the same architecture with constant EEG lowers FC Corr from $0.584$ to $0.264$, showing the benefit of conditioning on the recording. After removing the training-population FC template, correct-subject EEG outperforms wrong-subject EEG in all five folds, with a 95\% interval of $[0.070,0.280]$ for the matched-minus-wrong contrast. Within recordings, aligned EEG also improves dynamic-FC recovery over a 180\,s displacement, with an interval of $[0.016,0.041]$ for the aligned-minus-displaced contrast. This comparison holds subject identity fixed, extending the evidence from subject pairing to temporal alignment. Together, these controls link recovery to the availability, identity, and timing of the supplied EEG (Appendix~\ref{app:specificity}).

\emph{Robustness across parcellations.}
The FC advantage persists at 256 and 512 output components, extending recovery to finer regional representations with the same EEG montage (Appendix~\ref{app:results:parcellation_scaling}). This comparison varies the granularity of the BOLD targets while keeping the acquired EEG information fixed.

\paragraph{Where the gain comes from}
\label{sec:experiments:ablation}
We first examine how the gains depend on the EEG representation and decoder, then assess the decoder's architecture and temporal context.

\emph{First axis (decoder vs encoder).}
The hybrid in Table~\ref{tab:main_comparison} examines how much of the improvement is retained with the baseline encoder. Combining the NeuroBOLT encoder with BOLDFlow's decoder raises FC Corr to $0.550$ on NeuroBOLT and $0.489$ on OpenNeuroSleep, recovering much of the full model's improvement. The REVE-based representation adds a further $0.034$/$0.039$ in FC Corr and improves temporal reconstruction on both datasets. The gains with the baseline encoder motivate a closer comparison of the decoder configurations.

\emph{Second axis (within-decoder isolation).}
Proposition~\ref{prop:mse_covariance} motivates evaluating decoder choices beyond pointwise reconstruction: at the population MSE optimum, predictions omit the conditional residual covariance that contributes to functional connectivity. We therefore hold REVE and the spectral branch fixed and compare regression with flow-based decoding (Table~\ref{tab:ablation_decoder}, Appendix~\ref{app:results:decoder}). Gaussian-source I-CFM raises FC Corr from MLP regression's $0.420$ to $0.461$, while T.~Corr falls from $0.315$ to $0.281$ and MSE rises from $0.241$ to $0.252$. OT coupling reaches FC Corr $0.470$, also at the cost of pointwise accuracy. Full BOLDFlow combines a learned source, $\beta$-NLL supervision, and I-CFM with AdaLN-Zero, reaching FC Corr $0.584$, T.~Corr $0.326$, and MSE $0.239$. This configuration improves connectivity while also exceeding MLP regression's pointwise accuracy.

Within these decoder configurations, the preferred velocity architecture also depends on the source and training objective. Under fixed-scale OT training, DiT reaches FC Corr $0.521$ versus AdaLN-Zero's $0.442$. With the learned source, $\beta$-NLL, and I-CFM held fixed, AdaLN-Zero reaches $0.584$ versus DiT's $0.568$. This reversal supports choosing the velocity architecture together with the source and training objective for connectivity recovery. Spectral-feature and electrode-coverage ablations are also reported in Appendix~\ref{app:additional_ablations}.

\emph{Context window and seq2seq operating point.}
Beyond decoder design, the context sweep examines when predicting multiple BOLD volumes improves reconstruction. Earlier volumes in each predicted block have less preceding EEG context within the input window. At 16\,s, four-volume prediction yields T.~Corr $0.235$ versus $0.281$ for single-volume prediction; at 32\,s, it reaches $0.326$ versus $0.317$ (Table~\ref{tab:context_sweep_extended}, Appendix~\ref{app:results:seq2seq}). Extending context to 34 or 36\,s gives no further gain. This supports the selected 32\,s context and four-volume output, with overlapping blocks providing multiple estimates of each TR. The accompanying alignment analysis details the context available to each output.

\paragraph{Toward native uncertainty}
\label{sec:experiments:uq}

\begin{table}[t]
\centering
\caption{\textbf{Uncertainty quantification on NeuroBOLT} (DiFuMo-64; 5 folds, 3 seeds; mean $\pm$ std over 15 runs). Top: fixed-$\sigma$ pipeline (T.~Corr $0.321$; heteroscedastic head $0.276^\dagger$). Middle/bottom: post-hoc/native UQ on BOLDFlow (reference sampled-trajectory T.~Corr $0.326$; native intervals are centered on ensemble-mean regional BOLD, Appendix~\ref{app:uq_details}). \textbf{Bold}: best per column; Cov@$95\%$ closest to $0.95$ is best.}
\label{tab:uq_comparison}
\begin{tabular*}{\textwidth}{@{\extracolsep{\fill}}lccc@{}}
\toprule
\textbf{Method} & \textbf{Spearman $\uparrow$} & \textbf{Cal.~Err.~$\downarrow$} & \textbf{Cov@95\%} \\
\midrule
Source noise ($\sigma{=}0.1, K{=}20$) & 0.034$_{\pm\text{0.002}}$ & 0.500$_{\pm\text{0.004}}$ & 0.038$_{\pm\text{0.001}}$ \\
MC-Dropout ($p{=}0.1, K{=}20$) & 0.005$_{\pm\text{0.002}}$ & 0.520$_{\pm\text{0.003}}$ & 0.012$_{\pm\text{0.001}}$ \\
Deep ensembles ($M{=}5$ seeds) & 0.045$_{\pm\text{0.004}}$ & 0.470$_{\pm\text{0.004}}$ & 0.080$_{\pm\text{0.003}}$ \\
Heteroscedastic output head$^\dagger$ & 0.060$_{\pm\text{0.004}}$ & 0.245$_{\pm\text{0.004}}$ & 0.620$_{\pm\text{0.005}}$ \\
\midrule
Error Predictor (EP) & 0.110$_{\pm\text{0.006}}$ & 0.095$_{\pm\text{0.001}}$ & 0.842$_{\pm\text{0.002}}$ \\
Last-layer Laplace & 0.195$_{\pm\text{0.009}}$ & 0.305$_{\pm\text{0.002}}$ & 0.460$_{\pm\text{0.006}}$ \\
EP $+$ Laplace rank-avg fusion & 0.175$_{\pm\text{0.006}}$ & 0.025$_{\pm\text{0.001}}$ & 0.882$_{\pm\text{0.001}}$ \\
\midrule
Raw ensemble & 0.155$_{\pm\text{0.006}}$ & 0.330$_{\pm\text{0.003}}$ & 0.385$_{\pm\text{0.004}}$ \\
\quad $+$ scalar recalibration ($\alpha{\approx}4.6$) & 0.155$_{\pm\text{0.006}}$ & \textbf{0.011}$_{\pm\text{0.001}}$ & \textbf{0.948}$_{\pm\text{0.002}}$ \\
\quad $+$ rank-avg fusion with Laplace & \textbf{0.225}$_{\pm\text{0.006}}$ & 0.020$_{\pm\text{0.001}}$ & 0.892$_{\pm\text{0.002}}$ \\
\bottomrule
\end{tabular*}
\end{table}

The distributional prior in Eq.~\eqref{eq:learned_source} offers a path toward per-prediction uncertainty as a byproduct of the architecture (Table~\ref{tab:uq_comparison}). Repeated predictions provide input-conditional ensemble spread without a separate uncertainty head, while connectivity retains its sampled-trajectory readout.

\emph{Diagnosis.}
On the fixed-scale pipeline, source noise, MC-Dropout, and deep ensembles yield weak error rankings and insufficient coverage. A heteroscedastic output head improves coverage but lowers T.~Corr from $0.321$ to $0.276$. The transport diagnostic in Appendix~\ref{app:uq:diversity} shows substantial contraction of source spread in the fixed-scale configuration; increasing its source scale only at inference preserves more spread but reduces temporal accuracy. These results motivate learning input-dependent source variation together with the flow.

\emph{Native predictive spread.}
The full configuration retains more source spread through transport and reaches Spearman $0.155$, exceeding the fixed-scale alternatives in Table~\ref{tab:uq_comparison}. The held-out analyses in Appendix~\ref{app:uq_details} further characterize this signal: spread is higher in deep-gray and cerebellar components than in cortical components, and increases with temporal roughness of measured BOLD. At the connectivity level, selecting the least-uncertain half of FC edges reduces error by $6.9\%$ $[2.0\%,11.5\%]$ relative to a random half. This links ensemble spread to a practical use of the recovered connectomes: identifying connections with lower reconstruction error.

\emph{Calibration and complementary ranking.}
The raw ensemble provides useful error ordering, but its intervals remain too narrow. A single validation-fitted multiplier $\alpha{\approx}4.6$ raises nominal 95\% coverage from $0.385$ to $\mathbf{0.948}$ and reduces calibration error to $\mathbf{0.011}$, preserving the native ranking. Last-layer Laplace offers complementary ranking information: it reaches Spearman $0.195$, and rank-average fusion with native spread reaches $\mathbf{0.225}$, above either alone and EP $+$ Laplace. Scalar recalibration thus supports regional prediction intervals, while fusion improves error ordering using an additional uncertainty estimate.

\section{Conclusion}
\label{sec:conclusion}

BOLDFlow reframes EEG-to-fMRI synthesis as distributional, network-level prediction. It models $\hat p_\Omega(\mathbf y\mid\mathbf x)$ over regional BOLD activity using conditional flow matching with a learned EEG-conditioned source. The covariance analysis connects this formulation to its connectivity readout: conditional-mean prediction omits residual cross-region covariance, while averaging sampled trajectories attenuates that component (Proposition~\ref{prop:mse_covariance} and Corollary~\ref{cor:sampled_fc}). Joint generation and the sampled-trajectory readout retain the model's regional relationships for FC estimation.

Across subject-disjoint evaluations on \textsc{NeuroBOLT} and \textsc{OpenNeuroSleep}, BOLDFlow improves FC recovery together with temporal reconstruction. The gains extend to individual signatures and community organization, while input controls link recovery to the availability, identity, and temporal alignment of the supplied EEG. These results connect the distributional formulation to recovery of measured network structure across rest and sleep. Repeated predictions additionally provide native ensemble spread, supporting recalibrated regional prediction intervals and selection of FC edges with lower reconstruction error.

The evidence comes from simultaneous, in-scanner recordings of healthy adults. A central next step is to establish how well connectivity recovery and uncertainty calibration persist across larger cohorts, task states, and outside-scanner EEG. These extensions will determine how broadly the approach can support connectome-level analysis; Appendix~\ref{app:impact} develops the limitations and broader implications.

\subsection*{AI use statement}
We used generative AI to assist with drafting and polishing the manuscript, searching for relevant literature, and providing feedback on mathematical arguments, and experimental controls during revision. The authors are responsible for the final text, analyses, and claims.

\subsection*{Reproducibility statement}
Architecture, optimization, prediction readouts and subject-disjoint evaluation are described in Appendices~\ref{app:datasets}--\ref{app:implementation}; covariance derivations appear in Appendix~\ref{app:expressivity}. Code: \url{https://github.com/Prot10/boldflow}.

\bibliographystyle{iclr2027_conference}
\bibliography{references}

@inproceedings{neurobolt,
  title={NeuroBOLT: Resting-State {EEG}-to-f{MRI} Synthesis with Multi-dimensional Feature Mapping},
  author={Li, Yamin and Lou, Ange and Xu, Ziyuan and Zhang, Shengchao and Wang, Shiyu and Englot, Dario J. and Kolouri, Soheil and Moyer, Daniel and Bayrak, Roza G. and Chang, Catie},
  booktitle={Advances in Neural Information Processing Systems (NeurIPS)},
  year={2024},
}

@inproceedings{elouahidi2025reve,
  title={{REVE}: A Foundation Model for {EEG} -- Adapting to Any Setup with Large-Scale Pretraining on 25,000 Subjects},
  author={El Ouahidi, Yassine and Lys, Jonathan and Th{\"o}lke, Philipp and Farrugia, Nicolas and Pasdeloup, Bastien and Gripon, Vincent and Jerbi, Karim and Lioi, Giulia},
  booktitle={Advances in Neural Information Processing Systems},
  volume={38, Main Conference},
  pages={22541--22577},
  publisher={Curran Associates, Inc.},
  doi={10.52202/085713-0760},
  year={2025},
}

@inproceedings{jiang2024labram,
  title={{LaBraM}: Large Brain Model for Learning Generic Representations with Tremendous {EEG} Data in {BCI}},
  author={Jiang, Wei-Bang and Zhao, Li-Ming and Lu, Bao-Liang},
  booktitle={International Conference on Learning Representations (ICLR)},
  year={2024},
}

@inproceedings{lipman2023,
  title={Flow Matching for Generative Modeling},
  author={Lipman, Yaron and Chen, Ricky T. Q. and Ben-Hamu, Heli and Nickel, Maximilian and Le, Matt},
  booktitle={International Conference on Learning Representations (ICLR)},
  year={2023},
}

@article{tong2024,
  title={Improving and Generalizing Flow-Based Generative Models with Minibatch Optimal Transport},
  author={Tong, Alexander and Fatras, Kilian and Malkin, Nikolay and Huguet, Guillaume and Zhang, Yanlei and Rector-Brooks, Jarrid and Wolf, Guy and Bengio, Yoshua},
  journal={Transactions on Machine Learning Research},
  year={2024},
}

@inproceedings{pooladian2023,
  title={Multisample Flow Matching: Straightening Flows with Minibatch Couplings},
  author={Pooladian, Aram-Alexandre and Ben-Hamu, Heli and Domingo-Enrich, Carles and Amos, Brandon and Lipman, Yaron and Chen, Ricky T. Q.},
  booktitle={International Conference on Machine Learning (ICML)},
  year={2023},
}

@inproceedings{peebles2023dit,
  title={Scalable Diffusion Models with Transformers},
  author={Peebles, William and Xie, Saining},
  booktitle={International Conference on Computer Vision (ICCV)},
  year={2023},
}

@inproceedings{katharopoulos2020,
  title={Transformers are {RNN}s: Fast Autoregressive Transformers with Linear Attention},
  author={Katharopoulos, Angelos and Vyas, Apoorv and Pappas, Nikolaos and Fleuret, Fran{\c{c}}ois},
  booktitle={Proceedings of the 37th International Conference on Machine Learning},
  series={Proceedings of Machine Learning Research},
  volume={119},
  pages={5156--5165},
  publisher={PMLR},
  year={2020},
}

@inproceedings{tancik2020fourier,
  title={Fourier Features Let Networks Learn High Frequency Functions in Low Dimensional Domains},
  author={Tancik, Matthew and Srinivasan, Pratul P. and Mildenhall, Ben and Fridovich-Keil, Sara and Raghavan, Nithin and Singhal, Utkarsh and Ramamoorthi, Ravi and Barron, Jonathan T. and Ng, Ren},
  booktitle={Advances in Neural Information Processing Systems (NeurIPS)},
  year={2020},
}

@article{glover1999,
  title={Deconvolution of Impulse Response in Event-Related {BOLD} f{MRI}},
  author={Glover, Gary H.},
  journal={NeuroImage},
  volume={9},
  number={4},
  pages={416--429},
  year={1999},
}

@article{goldman2002,
  title={Simultaneous {EEG} and f{MRI} of the Alpha Rhythm},
  author={Goldman, Robin I. and Stern, John M. and Engel Jr., Jerome and Cohen, Mark S.},
  journal={NeuroReport},
  volume={13},
  number={18},
  pages={2487--2492},
  year={2002},
}

@article{laufs2003,
  title={{EEG}-Correlated f{MRI} of Human Alpha Activity},
  author={Laufs, Helmut and Kleinschmidt, Andreas and Beyerle, Armin and Eger, Evelyn and Salek-Haddadi, Afraim and Preibisch, Christine and Krakow, Karsten},
  journal={NeuroImage},
  volume={19},
  number={4},
  pages={1463--1476},
  year={2003},
}

@article{dadi2020,
  title={Fine-grain Atlases of Functional Modes for f{MRI} Analysis},
  author={Dadi, Kamalaker and Varoquaux, Ga{\"e}l and Machlouzarides-Shalit, Antonia and Gorgolewski, Krzysztof J. and Wassermann, Demian and Thirion, Bertrand and Mensch, Arthur},
  journal={NeuroImage},
  volume={221},
  pages={117126},
  year={2020},
}

@article{allen2000,
  title={A Method for Removing Imaging Artifact from Continuous {EEG} Recorded during Functional {MRI}},
  author={Allen, P. J. and Josephs, O. and Turner, R.},
  journal={NeuroImage},
  volume={12},
  number={2},
  pages={230--239},
  year={2000},
}

@article{allen1998,
  title={Identification of {EEG} Events in the {MR} Scanner: The Problem of Pulse Artifact and a Method for Its Subtraction},
  author={Allen, P. J. and Polizzi, G. and Krakow, K. and Fish, D. R. and Lemieux, L.},
  journal={NeuroImage},
  volume={8},
  number={3},
  pages={229--239},
  year={1998},
}

@inproceedings{calhas2023,
  title={{EEG} to {fMRI} Synthesis Benefits from Attentional Graphs of Electrode Relationships},
  author={Calhas, David and Henriques, Rui},
  booktitle={Proceedings of the 8th Machine Learning for Healthcare Conference},
  series={Proceedings of Machine Learning Research},
  volume={219},
  pages={76--93},
  year={2023},
  publisher={PMLR},
}

@inproceedings{liu2019transcoding,
  title={A Convolutional Neural Network for Transcoding Simultaneously Acquired {EEG}-{fMRI} Data},
  author={Liu, Xueqing and Sajda, Paul},
  booktitle={9th International IEEE/EMBS Conference on Neural Engineering},
  pages={477--482},
  year={2019},
  organization={IEEE},
}

@article{kovalev2022,
  title={{fMRI} from {EEG} is only Deep Learning away: the use of interpretable {DL} to unravel {EEG}-{fMRI} relationships},
  author={Kovalev, Alexander and Mikheev, Ilia and Ossadtchi, Alexei},
  journal={arXiv preprint arXiv:2211.02024},
  year={2022},
}

@inproceedings{lanzino2024,
  title={Neural Transcoding Vision Transformers for {EEG}-to-{fMRI} Synthesis},
  author={Lanzino, Romeo and Fontana, Federico and Cinque, Luigi and Scarcello, Francesco and Maki, Atsuto},
  booktitle={Computer Vision -- ECCV 2024 Workshops},
  series={Lecture Notes in Computer Science},
  volume={15642},
  pages={53--70},
  publisher={Springer},
  doi={10.1007/978-3-031-91907-7_4},
  year={2025},
}

@article{yao2025,
  title={{CATD}: Unified Representation Learning for {EEG}-to-{fMRI} Cross-Modal Generation},
  author={Yao, Weiheng and Lyu, Zhihan and Mahmud, Mufti and Zhong, Ning and Lei, Baiying and Wang, Shuqiang},
  journal={IEEE Transactions on Medical Imaging},
  volume={44},
  number={7},
  pages={2757--2767},
  year={2025},
}

@article{donoso2025strategies,
  title={Neural Networks and Foundation Models: Two Strategies for {EEG}-to-{fMRI} Prediction},
  author={Donoso, Ma{\"e}l},
  journal={Frontiers in Systems Biology},
  volume={5},
  pages={1715692},
  doi={10.3389/fsysb.2025.1715692},
  year={2025},
}

@article{logothetis2001,
  title={Neurophysiological investigation of the basis of the {fMRI} signal},
  author={Logothetis, Nikos K. and Pauls, Jon and Augath, Mark and Trinath, Trinath and Oeltermann, Axel},
  journal={Nature},
  volume={412},
  number={6843},
  pages={150--157},
  year={2001},
}

@article{mantini2007,
  title={Electrophysiological signatures of resting state networks in the human brain},
  author={Mantini, Dante and Perrucci, Mauro G. and Del Gratta, Cosimo and Romani, Gian Luca and Corbetta, Maurizio},
  journal={Proceedings of the National Academy of Sciences},
  volume={104},
  number={32},
  pages={13170--13175},
  year={2007},
}

@article{meirhasson2014,
  title={An {EEG} Finger-Print of {fMRI} deep regional activation},
  author={Meir-Hasson, Yehudit and Kinreich, Sivan and Podlipsky, Ilana and Hendler, Talma and Intrator, Nathan},
  journal={NeuroImage},
  volume={102},
  pages={128--141},
  year={2014},
}

@article{kostas2021,
  title={{BENDR}: Using Transformers and a Contrastive Self-Supervised Learning Task to Learn From Massive Amounts of {EEG} Data},
  author={Kostas, Demetres and Aroca-Ouellette, St{\'e}phane and Rudzicz, Frank},
  journal={Frontiers in Human Neuroscience},
  volume={15},
  pages={653659},
  year={2021},
}

@inproceedings{yang2023biot,
  title={{BIOT}: Biosignal Transformer for Cross-Data Learning in the Wild},
  author={Yang, Chaoqi and Westover, M. Brandon and Sun, Jimeng},
  booktitle={Advances in Neural Information Processing Systems},
  year={2023},
}

@inproceedings{wang2024eegpt,
  title={{EEGPT}: Pretrained Transformer for Universal and Reliable Representation of {EEG} Signals},
  author={Wang, Guangyu and Liu, Wenchao and He, Yuhong and Xu, Cong and Ma, Lin and Li, Haifeng},
  booktitle={Advances in Neural Information Processing Systems},
  year={2024},
}

@inproceedings{wang2025cbramod,
  title={{CBraMod}: A Criss-Cross Brain Foundation Model for {EEG} Decoding},
  author={Wang, Jiquan and Zhao, Sha and Luo, Zhiling and Zhou, Yangxuan and Jiang, Haiteng and Li, Shijian and Li, Tao and Pan, Gang},
  booktitle={International Conference on Learning Representations},
  year={2025},
}

@inproceedings{bose2024foldflow,
  title={{SE(3)}-Stochastic Flow Matching for Protein Backbone Generation},
  author={Bose, Avishek Joey and Akhound-Sadegh, Tara and Huguet, Guillaume and Fatras, Kilian and Rector-Brooks, Jarrid and Liu, Cheng-Hao and Nica, Andrei Cristian and Korablyov, Maksym and Bronstein, Michael M. and Tong, Alexander},
  booktitle={International Conference on Learning Representations},
  year={2024},
}

@article{issachar2025conditional,
  title={Designing a Conditional Prior Distribution for Flow-Based Generative Models},
  author={Issachar, Noam and Salama, Mohammad and Fattal, Raanan and Benaim, Sagie},
  journal={Transactions on Machine Learning Research},
  year={2025},
}

@inproceedings{perez2018film,
  title={{FiLM}: Visual Reasoning with a General Conditioning Layer},
  author={Perez, Ethan and Strub, Florian and de Vries, Harm and Dumoulin, Vincent and Courville, Aaron C.},
  booktitle={Proceedings of the AAAI Conference on Artificial Intelligence},
  year={2018},
}

@inproceedings{gal2016dropout,
  title={Dropout as a {B}ayesian Approximation: Representing Model Uncertainty in Deep Learning},
  author={Gal, Yarin and Ghahramani, Zoubin},
  booktitle={International Conference on Machine Learning (ICML)},
  year={2016},
}

@inproceedings{lakshminarayanan2017,
  title={Simple and Scalable Predictive Uncertainty Estimation using Deep Ensembles},
  author={Lakshminarayanan, Balaji and Pritzel, Alexander and Blundell, Charles},
  booktitle={Advances in Neural Information Processing Systems (NeurIPS)},
  year={2017},
}

@article{bramlage2025iocue,
  title={Principled Input-Output-Conditioned Post-Hoc Uncertainty Estimation for Regression Networks},
  author={Bramlage, Lennart and Curio, Crist{\'o}bal},
  journal={arXiv preprint arXiv:2506.00918},
  year={2025},
}

@inproceedings{daxberger2021laplace,
  title={Laplace Redux---Effortless {B}ayesian Deep Learning},
  author={Daxberger, Erik and Kristiadi, Agustinus and Immer, Alexander and Eschenhagen, Runa and Bauer, Matthias and Hennig, Philipp},
  booktitle={Advances in Neural Information Processing Systems (NeurIPS)},
  year={2021},
}

@inproceedings{seitzer2022,
  title={On the Pitfalls of Heteroscedastic Uncertainty Estimation with Probabilistic Neural Networks},
  author={Seitzer, Maximilian and Tavakoli, Arash and Antic, Dimitrije and Martius, Georg},
  booktitle={International Conference on Learning Representations (ICLR)},
  year={2022},
}

@inproceedings{stirn2023faithful,
  title={Faithful Heteroscedastic Regression with Neural Networks},
  author={Stirn, Andrew and Wessels, Harm and Schertzer, Megan and Pereira, Laura and Sanjana, Neville E. and Knowles, David A.},
  booktitle={International Conference on Artificial Intelligence and Statistics (AISTATS)},
  year={2023},
}

@inproceedings{kendall2017uncertainty,
  title={What Uncertainties Do We Need in {B}ayesian Deep Learning for Computer Vision?},
  author={Kendall, Alex and Gal, Yarin},
  booktitle={Advances in Neural Information Processing Systems (NeurIPS)},
  year={2017},
}

@article{flowecg2025,
  title={{FlowECG}: Using Flow Matching to Create a More Efficient {ECG} Signal Generator},
  author={Bondar, Vitalii and Semenov, Serhii and Babenko, Vira and Holovniak, Dmytro},
  journal={arXiv preprint arXiv:2509.10491},
  year={2025},
}

@inproceedings{kollovieh2025tsflow,
  title={Flow Matching with {G}aussian Process Priors for Probabilistic Time Series Forecasting},
  author={Kollovieh, Marcel and Lienen, Marten and L{\"u}dke, David and Schwinn, Leo and G\"{u}nnemann, Stephan},
  booktitle={International Conference on Learning Representations (ICLR)},
  year={2025},
}

@book{bishop2006prml,
  title={Pattern Recognition and Machine Learning},
  author={Bishop, Christopher M.},
  year={2006},
  publisher={Springer},
  address={New York},
}

@article{drysdale2017depression,
  title={Resting-state connectivity biomarkers define neurophysiological subtypes of depression},
  author={Drysdale, Andrew T. and Grosenick, Logan and Downar, Jonathan and Dunlop, Katharine and Mansouri, Farrokh and Meng, Yue and Fetcho, Robert N. and Zebley, Benjamin and Oathes, Desmond J. and Etkin, Amit and Schatzberg, Alan F. and Sudheimer, Keith and Keller, Jennifer and Mayberg, Helen S. and Gunning, Faith M. and Alexopoulos, George S. and Fox, Michael D. and Pascual-Leone, Alvaro and Voss, Henning U. and Casey, B. J. and Dubin, Marc J. and Liston, Conor},
  journal={Nature Medicine},
  volume={23},
  number={1},
  pages={28--38},
  year={2017},
}

@article{finn2015fingerprint,
  title={Functional connectome fingerprinting: identifying individuals using patterns of brain connectivity},
  author={Finn, Emily S. and Shen, Xilin and Scheinost, Dustin and Rosenberg, Monica D. and Huang, Jessica and Chun, Marvin M. and Papademetris, Xenophon and Constable, R. Todd},
  journal={Nature Neuroscience},
  volume={18},
  number={11},
  pages={1664--1671},
  year={2015},
}

@article{smith2015axis,
  title={A positive-negative mode of population covariation links brain connectivity, demographics and behavior},
  author={Smith, Stephen M. and Nichols, Thomas E. and Vidaurre, Diego and Winkler, Anderson M. and Behrens, Timothy E. J. and Glasser, Matthew F. and Ugurbil, Kamil and Barch, Deanna M. and Van Essen, David C. and Miller, Karla L.},
  journal={Nature Neuroscience},
  volume={18},
  number={11},
  pages={1565--1567},
  year={2015},
}

@article{xia2018dimensions,
  title={Linked dimensions of psychopathology and connectivity in functional brain networks},
  author={Xia, Cedric Huchuan and Ma, Zongming and Ciric, Rastko and Gu, Shi and Betzel, Richard F. and Kaczkurkin, Antonia N. and Calkins, Monica E. and Cook, Philip A. and Garc{\'\i}a de la Garza, Angel and Vandekar, Simon N. and Cui, Zaixu and Moore, Tyler M. and Roalf, David R. and Ruparel, Kosha and Wolf, Daniel H. and Davatzikos, Christos and Gur, Ruben C. and Gur, Raquel E. and Shinohara, Russell T. and Bassett, Danielle S. and Satterthwaite, Theodore D.},
  journal={Nature Communications},
  volume={9},
  number={1},
  pages={3003},
  year={2018},
}

@article{fornito2015connectomic,
  title={The connectomics of brain disorders},
  author={Fornito, Alex and Zalesky, Andrew and Breakspear, Michael},
  journal={Nature Reviews Neuroscience},
  volume={16},
  number={3},
  pages={159--172},
  year={2015},
}

@article{achard2007,
  title={Efficiency and Cost of Economical Brain Functional Networks},
  author={Achard, Sophie and Bullmore, Edward T.},
  journal={PLOS Computational Biology},
  volume={3},
  number={2},
  pages={e17},
  year={2007},
  doi={10.1371/journal.pcbi.0030017},
}

@article{gu2023eegfmri,
  title={Simultaneous {EEG} and functional {MRI} data during rest and sleep from humans},
  author={Gu, Yameng and Sainburg, Lucas E. and Han, Feng and Liu, Xiao},
  journal={Data in Brief},
  volume={48},
  pages={109059},
  year={2023},
}

@article{friston1994functional,
  title={Functional and Effective Connectivity in Neuroimaging: A Synthesis},
  author={Friston, Karl J.},
  journal={Human Brain Mapping},
  volume={2},
  number={1-2},
  pages={56--78},
  year={1994},
  doi={10.1002/hbm.460020107},
}

@inproceedings{li2026unebolt,
  title     = {{UnEBOLT}: A Unified Model for {EEG}-to-{BOLD} Translation and Functional Connectivity Reconstruction},
  author    = {Li, Yamin and Lou, Ange and Li, Chang and Wang, Shiyu and Pourmotabbed, Haatef and Xu, Ziyuan and Zhang, Shengchao and Englot, Dario J. and Kolouri, Soheil and Moyer, Daniel and Bayrak, Roza G. and Chang, Catie},
  booktitle = {Proceedings of The 9th International Conference on Medical Imaging with Deep Learning},
  series    = {Proceedings of Machine Learning Research},
  volume    = {315},
  pages     = {2338--2351},
  publisher = {PMLR},
  year      = {2026}
}

@inproceedings{li2026uniefs,
  title     = {Mind the State: Towards Unified, Context-Aware {EEG}-to-{fMRI} Synthesis},
  author    = {Li, Yamin and Wang, Shiyu and Li, Chang and Lou, Ange and Pourmotabbed, Haatef and Goodale, Sarah and Englot, Dario and Moyer, Daniel and Bayrak, Roza G. and Chang, Catie},
  booktitle = {Proceedings of the 43rd International Conference on Machine Learning},
  year      = {2026}
}

\newpage
\appendix

\section{Dataset Details and Model Development}
\label{app:datasets}

\paragraph{NeuroBOLT.}
The resting-state dataset contains 22 healthy participants (mean age $35.2\pm16.9$ years, 12 female); seven contributed two scans, giving 29 scans~\citep{neurobolt}. Participants rested with their eyes closed throughout the scans. EEG was acquired at 5\,kHz using an MR-compatible BrainAmp system with FCz reference; the analysis uses 26 scalp channels, excluding auxiliary EOG, EMG, and ECG channels. BOLD was acquired on a 3T Philips scanner with multi-echo EPI, TR$=2.1$\,s and TE$\in\{13,31,49\}$\,ms. Dataset-specific details follow the original release. The public release provides preprocessed DiFuMo component time series rather than fMRI volumes, so other parcellations cannot be extracted; we therefore also use DiFuMo for OpenNeuroSleep to keep the two benchmarks comparable.

\paragraph{OpenNeuroSleep.}
OpenNeuro ds003768 contains simultaneous EEG--fMRI recordings from 33 healthy participants (mean age $22.1\pm3.2$ years, 17 male/16 female) acquired during rest and sleep~\citep{gu2023eegfmri}. Our evaluation uses 229 rest/sleep scans from this cohort. EEG was acquired at 5\,kHz with FCz reference and AFz ground; we use 30 scalp channels. The fMRI acquisition used a 3T Siemens Prisma Fit with TR$=2.1$\,s, TE$=25$\,ms, $3\times3$\,mm in-plane resolution, 4\,mm slices, and 35 slices. The release includes sleep-stage annotations in 30-s epochs. The reported comparison pools the dataset's rest/sleep recordings.

\paragraph{Preprocessing.}
\label{app:datasets:preprocessing}
EEG undergoes gradient-artifact template subtraction~\citep{allen2000} and ballistocardiogram correction~\citep{allen1998}, followed by 0.5\,Hz high-pass filtering, resampling to 200\,Hz, per-channel z-scoring, and clipping to $\pm15$ standard deviations. Context windows span 32\,s and end at the corresponding fMRI trigger. fMRI preprocessing includes motion and slice-timing correction, spatial normalization, confound regression using motion parameters and their derivatives together with white-matter/CSF signals, and projection onto DiFuMo components~\citep{dadi2020}. After 0.15\,Hz low-pass filtering, each BOLD component is demeaned within its scan and divided by the 95th percentile of its absolute centered values plus $10^{-8}$, as implemented in the released preprocessing code. MSE is reported in these normalized target units. The trajectory audit compares outputs against the preprocessed targets, whose band limit is 0.15\,Hz.

\paragraph{Subject-disjoint partitions and validation.}
Five fixed outer folds partition participants, keeping all scans from each participant together. Each NeuroBOLT fold holds out 4--6 test subjects and a separate set of three validation subjects, leaving 13--15 training subjects. Validation subjects determine early stopping and checkpoint selection; test subjects are reserved for evaluation. The five test partitions cover the 22 participants once. OpenNeuroSleep uses its own subject-disjoint partitions. Scalar uncertainty recalibration is fitted on held-out validation residuals. Three training seeds per outer fold yield 15 runs for the main comparison, with participant cohorts shared across seeds.

\paragraph{Development history and replication.}
Approximately 300 NeuroBOLT training runs preceded the final configuration: about 130 used the reported architecture, and about 170 explored earlier variants. These runs cover parcellations, ablations, seed repeats, and earlier configurations. Choices covered EEG context, output aggregation, velocity family/depth, source parameterization, and encoder configuration, using validation subjects within the fixed folds. In a five-fold checkpoint audit, selected epochs were 7/7/7/12/15 of the 30-epoch cap; for four folds retaining both checkpoints, later training worsened validation MSE by 0.049. These observations document the effect of validation-based checkpoint selection. OpenNeuroSleep was excluded from architecture, hyperparameter, and schedule selection. The configuration selected on NeuroBOLT was trained separately on OpenNeuroSleep, adjusting the input channel count. This second dataset therefore tests replication of a fixed configuration under a different acquisition distribution.

\paragraph{Data availability and ethics.}
\label{app:datasets:licenses}
NeuroBOLT is used under the terms of its original release; OpenNeuroSleep is available as ds003768. DiFuMo is used for academic research under its released license. The data are de-identified recordings collected with consent and ethics approval documented by the original providers. We collected no new human-subject data.

\section{Implementation Details}
\label{app:implementation}

\paragraph{Architecture.}
\label{app:implementation:architecture}
The REVE temporal encoder is initialized from pretrained weights and fine-tuned end-to-end~\citep{elouahidi2025reve}. It processes 200-sample EEG patches at stride 180, uses a 512-dimensional embedding, 22 transformer blocks, eight attention heads, and coordinate-based Fourier positional encoding. Attention pooling yields one temporal embedding. The spectral stream computes STFT features with window sizes $\{100,200,400,800\}$ samples, projects and combines the scales, and uses four linear-attention layers with eight heads followed by mean pooling. The fused representation is $\operatorname{GELU}(\mathbf h_{\mathrm{temp}}+\mathbf h_{\mathrm{spec}})$.

The prior trunk has widths $512\to256\to128$ with GELU activations and separate mean and scale heads. Scales use $\operatorname{softplus}(\mathbf s)+0.05$; the scale-head weights start at zero and its bias initializes the scale at 0.20. The velocity network uses width 512, four AdaLN-Zero blocks, and feed-forward width 2048. The default output is a flattened $4\times R$ block; the sequence-to-one variant outputs $R$ values. The reported model has 96.4M parameters, including 70.2M initialized from REVE. The total changes with the output dimension and ablation. Table~\ref{tab:hyperparameters} summarizes the training and inference configuration.

\begin{table}[htbp]
\centering
\caption{\textbf{Training and inference configuration.}}
\label{tab:hyperparameters}
\small
\begin{tabular}{@{}ll@{}}
\toprule
Setting & Value \\
\midrule
Optimizer / weight decay & AdamW / 0.01 \\
Learning rate & $10^{-4}$, cosine decay to $10^{-6}$ \\
Warmup / epoch cap & 3 epochs / 30 epochs \\
Checkpoint / early stopping & Validation Pearson correlation / patience 10 \\
Batch size / gradient clipping & 32 / max norm 2.0 \\
Numerical precision & FP16 automatic mixed precision \\
Layer-wise learning-rate decay & None \\
Source regularizer & $\beta$-NLL, $\beta=0.5$, $\lambda=1$ \\
Coupling & Matched-example I-CFM \\
EEG context / output block & 32\,s / 4 TRs \\
ODE solver & Euler, 50 steps \\
FC readout / UQ ensemble & $M=1$ trajectory / $M=50$ trajectories \\
\bottomrule
\end{tabular}
\end{table}

\paragraph{Optimization.}
The REVE encoder and decoder use the same learning rate. Flow and prior losses jointly update the encoder, prior, and velocity parameters. Source samples are reparameterized without detaching their mean or scale from the flow objective. The auxiliary source loss and flow objective therefore jointly determine the learned source. The loss sums over target coordinates in its mathematical definition; a consistent coordinate average can equivalently be used for both terms in implementation.

\paragraph{Inference and aggregation.}
\label{app:implementation:inference}
The default FC prediction draws a Gaussian source for every anchor, transports it through the flow, and overlap-averages the predicted blocks. One full set of such draws is one sampled trajectory ($M=1$). Repeating the full procedure independently $M$ times provides both an ensemble-mean readout and an uncertainty estimate. The ensemble-mean readout averages per-TR predictions before computing temporal or FC metrics. UQ instead uses their mean and Bessel-corrected standard deviation at each output coordinate to construct regional intervals, while the FC readout remains a sampled trajectory.

A separate deterministic readout sets $\mathbf z_0=\boldsymbol\mu_\phi(\mathbf c)$ before integration. Runtime measurements in the original implementation used this deterministic readout: $127.7\pm9.4$\,ms per window at batch size 1, or 16.5\,ms per window at batch size 32, on an A100-PCIE-40GB with 50 Euler steps. A 50-member ensemble at batch size 1 took $4.68\pm0.18$\,s, with the encoder evaluated once per window (200 timed trials after 20 warmup trials).

\paragraph{Compute.}
\label{app:implementation:compute}
Each run uses one A100 40\,GB GPU and takes approximately 2.5 hours. Training one configuration across five folds and three seeds therefore takes approximately 37.5 GPU-hours; the broader development effort is described in Appendix~\ref{app:datasets}.

\paragraph{Baseline definitions.}
The comparisons separate the per-region NeuroBOLT formulation~\citep{neurobolt}, a joint-output adaptation, and a NeuroBOLT-encoder/BOLDFlow-decoder hybrid. UnEBOLT~\citep{li2026unebolt} is run with the authors' released code. REVE-NoFT and REVE-FT use an MLP readout with frozen and fine-tuned REVE, respectively. On OpenNeuroSleep, 9 of the 64 per-ROI NeuroBOLT$^\dagger$ models converge to near-constant outputs (MSE $\approx1.25$ each, versus $0.25$--$0.28$ for the other 55), which raises its 64-component mean MSE to $0.406$ (Table~\ref{tab:main_comparison}). The BOLDFlow$^\dagger$ row in the parcellation table denotes the BOLDFlow encoder pipeline with a joint MSE-trained MLP head; it is distinct from NeuroBOLT$^\dagger$. Main-comparison methods use the same subject partitions and evaluation metrics. Context and output-aggregation effects are assessed separately in Table~\ref{tab:context_sweep_extended}; these sweeps complement the encoder and decoder comparisons.

\begin{algorithm}[t]
\caption{BOLDFlow training and trajectory readouts.}
\label{alg:boldflow}
\begin{algorithmic}[1]
\REQUIRE Matched EEG windows and BOLD blocks; $\beta=0.5$, $\lambda=1$.
\STATE \textbf{Training:} encode $\mathbf c=\operatorname{Enc}_\psi(\mathbf x)$ and obtain $(\boldsymbol\mu,\boldsymbol\sigma)=\operatorname{Prior}_\phi(\mathbf c)$.
\STATE Draw $\boldsymbol\epsilon\sim\mathcal N(0,I)$ and $\tau\sim\mathcal U[0,1]$; set $\mathbf z_0=\boldsymbol\mu+\boldsymbol\sigma\odot\boldsymbol\epsilon$.
\STATE Form $\mathbf z_\tau=(1-\tau)\mathbf z_0+\tau\mathbf y$ and velocity target $\mathbf y-\mathbf z_0$.
\STATE Update all parameters using Eqs.~\eqref{eq:cfm_loss} and~\eqref{eq:prior_loss}.
\STATE \textbf{Inference:} encode each scan's EEG windows; choose repetition count $M$.
\FOR{$m=1,\ldots,M$}
\FOR{each anchor $t$}
\STATE Draw a fresh source $\mathbf z_0^{(m)}$ from the anchor's learned Gaussian.
\STATE Integrate 50 Euler steps and reshape to a $T_{\mathrm{out}}\times R$ block.
\ENDFOR
\STATE Overlap-average blocks into trajectory $\hat{\mathbf Y}^{(m)}$.
\ENDFOR
\STATE \textbf{Sampled-trajectory FC:} compute FC from $\hat{\mathbf Y}^{(1)}$.
\STATE \textbf{Ensemble-mean FC:} compute FC after averaging the $M$ trajectories.
\STATE \textbf{UQ:} compute per-TR, per-component ensemble mean and standard deviation; apply validation-fitted scalar recalibration to the latter.
\end{algorithmic}
\end{algorithm}

\section{Architecture and Temporal Context}
\label{app:architecture}
\label{app:results}

\paragraph{Positional encoding.}
REVE's coordinate-based encoding represents electrode position and patch time. We train separately on each dataset, using this encoding to represent its input montage.

\paragraph{Velocity blocks.}
For hidden state $\mathbf h$ and a modulation vector $\mathbf m$ obtained from the EEG embedding and sinusoidal flow-time embedding, each block computes
\begin{equation}
(\boldsymbol\gamma,\boldsymbol\beta,\boldsymbol a)=\operatorname{MLP}_{\mathrm{mod}}(\mathbf m),\quad
\tilde{\mathbf h}=(1+\boldsymbol\gamma)\odot\operatorname{LN}(\mathbf h)+\boldsymbol\beta,\quad
\mathbf h\leftarrow\mathbf h+\boldsymbol a\odot\operatorname{FFN}(\tilde{\mathbf h}).
\label{eq:adaln_block}
\end{equation}
Zero-initialized modulation makes the residual blocks initially act as identities. A final projection returns the predicted velocity in the target block space.

\paragraph{Alternative fusion.}
\label{app:architecture:gated_fusion}
\label{app:results:fusion}
The gated cross-attention ablation uses learnable queries over temporal and spectral representations, followed by a sigmoid gate and a feed-forward layer. Additive fusion yields higher FC Corr at all three tested parcellations (Table~\ref{tab:fusion_parcellation_app}), and remains the default. The small MSE advantage of gated fusion illustrates that the preferred configuration depends on the evaluation target.
\begin{table}[!htbp]
\centering
\caption{\textbf{Fusion strategy across parcellation granularities} on \textsc{NeuroBOLT} dataset with \textbf{BOLDFlow}. Best per parcellation in \textbf{bold}.}
\label{tab:fusion_parcellation_app}
\small
\begin{tabular}{@{}llccc@{}}
\toprule
\textbf{Parcellation} & \textbf{Fusion} & \textbf{T.~Corr.~$\uparrow$} & \textbf{MSE $\downarrow$} & \textbf{FC Corr.~$\uparrow$} \\
\midrule
\multirow{2}{*}{DiFuMo-64} & Additive & \textbf{0.326}$_{\pm\text{0.008}}$ & 0.239$_{\pm\text{0.002}}$ & \textbf{0.584}$_{\pm\text{0.017}}$ \\
 & Gated cross-attention & 0.307$_{\pm\text{0.009}}$ & \textbf{0.236}$_{\pm\text{0.003}}$ & 0.492$_{\pm\text{0.014}}$ \\
\midrule
\multirow{2}{*}{DiFuMo-256} & Additive & \textbf{0.288}$_{\pm\text{0.012}}$ & 0.252$_{\pm\text{0.002}}$ & \textbf{0.620}$_{\pm\text{0.018}}$ \\
 & Gated cross-attention & 0.278$_{\pm\text{0.008}}$ & \textbf{0.244}$_{\pm\text{0.004}}$ & 0.528$_{\pm\text{0.015}}$ \\
\midrule
\multirow{2}{*}{DiFuMo-512} & Additive & 0.256$_{\pm\text{0.010}}$ & 0.262$_{\pm\text{0.003}}$ & \textbf{0.550}$_{\pm\text{0.020}}$ \\
 & Gated cross-attention & \textbf{0.267}$_{\pm\text{0.009}}$ & \textbf{0.251}$_{\pm\text{0.002}}$ & 0.486$_{\pm\text{0.018}}$ \\
\bottomrule
\end{tabular}
\end{table}

\paragraph{Context and overlap.}
\label{app:results:seq2seq}
For a target TR $t$, the $K_t\leq T_{\mathrm{out}}$ blocks covering it contribute
\begin{equation}
\hat{\mathbf y}^{\mathrm{agg}}_t=\frac{1}{K_t}\sum_{k:\,t\in\mathrm{block}(k)}\hat{\mathbf y}^{(k)}_t.
\label{eq:seq2seq_agg}
\end{equation}
Conditioned on the contributing EEG windows, independent anchor draws contribute no cross-anchor covariance, so the conditional covariance of the average is the sum of their conditional covariances divided by $K_t^2$. Across EEG inputs, the predicted means can covary because their contexts overlap. Outputs at different TRs can also share a sampled block. Appendix~\ref{app:expressivity} derives the resulting covariance decomposition used in Corollary~\ref{cor:sampled_fc}.

\begin{figure}[t]
\centering
\includegraphics[width=\textwidth]{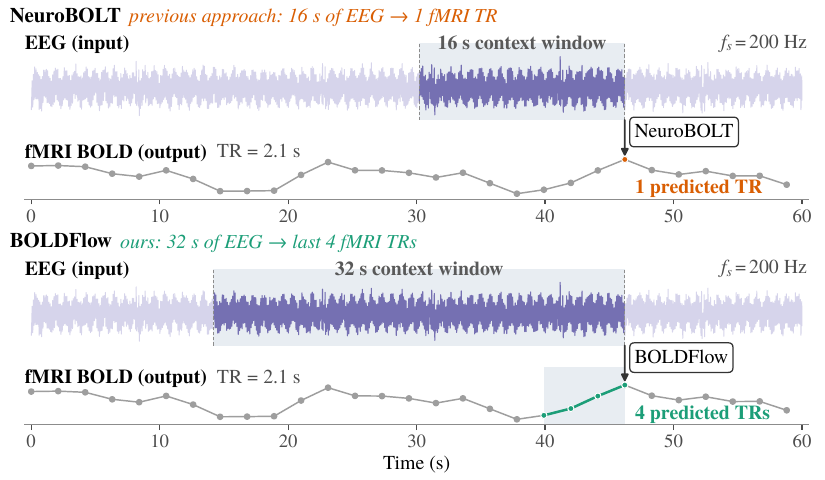}
\caption{\textbf{Temporal context and target blocks.} NeuroBOLT's original sequence-to-one configuration uses 16\,s of EEG. BOLDFlow predicts four trailing TRs from 32\,s; overlapping blocks are averaged during offline reconstruction.}
\label{fig:eeg_fmri_translation}
\end{figure}

The earliest output in a block ending at its EEG anchor has only
\begin{equation*}
\Delta_{\mathrm{eff}}=\Delta_{\mathrm{ctx}}-(T_{\mathrm{out}}-1)\mathrm{TR}
\end{equation*}
seconds of preceding EEG in that window. With 32\,s context and four outputs, this is 25.7\,s. Figure~\ref{fig:eeg_fmri_translation} illustrates the alignment of EEG context and target blocks. The complete overlap-aggregated estimate of a TR can also use EEG up to three TRs after that TR; the reported pipeline performs offline reconstruction.

Table~\ref{tab:context_sweep_extended} reports temporal accuracy and between-run dispersion across context lengths. At 16\,s, sequence-to-sequence underperforms sequence-to-one on T.~Corr ($0.235$ versus $0.281$); at 32\,s, the ordering reverses ($0.326$ versus $0.317$). Sequence-to-one peaks at 28\,s ($0.320\pm0.017$) and sequence-to-sequence at 32\,s ($0.326\pm0.008$). Extending the window to 34 or 36\,s gives no further gain in either formulation. The sweep supports the 32-s sequence-to-sequence operating point and shows that its benefit depends on the available EEG context.

\begin{table}[!htbp]
\centering
\caption{\textbf{Context-window sweep, seq2one vs.\ seq2seq.}
Temporal Pearson correlation as a function of the EEG input length $\Delta_{\mathrm{ctx}}$, at step 2\,s from 16 to 36\,s.
All runs on \textsc{NeuroBOLT} at DiFuMo-64. The seq2seq columns use $T_{\mathrm{out}}{=}4$ and the overlapping-window aggregation in Eq.~\eqref{eq:seq2seq_agg}, with $K_t\leq T_{\mathrm{out}}$ contributing blocks at TR $t$.}
\label{tab:context_sweep_extended}
\small
\begin{tabular}{@{}lcc@{}}
\toprule
\textbf{Window $\Delta_{\mathrm{ctx}}$} & \textbf{Seq2one $r$\,$\uparrow$} & \textbf{Seq2seq $T_{\mathrm{out}}{=}4$ $r$\,$\uparrow$} \\
\midrule
16\,s & $0.281_{\pm\text{0.013}}$ & $0.235_{\pm\text{0.011}}$ \\
18\,s & $0.291_{\pm\text{0.014}}$ & $0.265_{\pm\text{0.012}}$ \\
20\,s & $0.310_{\pm\text{0.012}}$ & $0.285_{\pm\text{0.012}}$ \\
22\,s & $0.306_{\pm\text{0.015}}$ & $0.303_{\pm\text{0.011}}$ \\
24\,s & $0.302_{\pm\text{0.017}}$ & $0.310_{\pm\text{0.011}}$ \\
26\,s & $0.311_{\pm\text{0.017}}$ & $0.318_{\pm\text{0.010}}$ \\
28\,s & $\mathbf{0.320}_{\pm\text{0.017}}$ & $0.322_{\pm\text{0.009}}$ \\
30\,s & $0.318_{\pm\text{0.015}}$ & $0.324_{\pm\text{0.009}}$ \\
32\,s & $0.317_{\pm\text{0.013}}$ & $\mathbf{0.326}_{\pm\text{0.008}}$ \\
34\,s & $0.316_{\pm\text{0.013}}$ & $0.325_{\pm\text{0.008}}$ \\
36\,s & $0.312_{\pm\text{0.014}}$ & $0.322_{\pm\text{0.008}}$ \\
\bottomrule
\end{tabular}
\end{table}

\paragraph{Decoder ablations.}
\label{app:results:decoder}

\begin{table}[!htbp]
\centering
\caption{\textbf{Decoder ablations on NeuroBOLT.} The encoder is REVE with the spectral branch, additive fusion, attention pooling, and 32-s context. L0/L0$^\prime$ compare linear/MLP regression. L1--L3 change the source, coupling, and auxiliary loss under MLP velocity. The middle block changes velocity architecture at the L3 configuration; the bottom block compares velocity networks under learned-source I-CFM with $\beta$-NLL. The full-versus-L4 comparison changes the source/loss/coupling bundle, rather than one factor.}
\label{tab:ablation_decoder}
\adjustbox{max width=\textwidth}{
\small
\begin{tabular}{@{}lcccc@{}}
\toprule
\textbf{Configuration} & \textbf{T.~Corr.~$\uparrow$} & \textbf{MSE $\downarrow$} & \textbf{FC Corr.~$\uparrow$} & \textbf{$\Delta$ FC vs L0} \\
\midrule
\multicolumn{5}{@{}l}{\textit{Decoder family (MLP velocity):}} \\
\quad L0: Linear regression & 0.299$_{\pm\text{0.013}}$ & 0.243$_{\pm\text{0.002}}$ & 0.397$_{\pm\text{0.018}}$ & -- \\
\quad L0$^\prime$: MLP regression & 0.315$_{\pm\text{0.012}}$ & 0.241$_{\pm\text{0.002}}$ & 0.420$_{\pm\text{0.017}}$ & +0.023 \\
\quad L1: Gaussian source, I-CFM & 0.281$_{\pm\text{0.013}}$ & 0.252$_{\pm\text{0.002}}$ & 0.461$_{\pm\text{0.016}}$ & +0.064 \\
\quad L2: Gaussian source, OT & 0.293$_{\pm\text{0.012}}$ & 0.249$_{\pm\text{0.002}}$ & 0.470$_{\pm\text{0.016}}$ & +0.073 \\
\quad L3: Fixed-$\sigma$ source, OT & 0.299$_{\pm\text{0.012}}$ & 0.246$_{\pm\text{0.002}}$ & 0.452$_{\pm\text{0.015}}$ & +0.055 \\
\midrule
\multicolumn{5}{@{}l}{\textit{Velocity architecture (source, coupling, and loss fixed at L3):}} \\
\quad L3 + DiT & 0.304$_{\pm\text{0.010}}$ & 0.243$_{\pm\text{0.002}}$ & 0.521$_{\pm\text{0.015}}$ & +0.124 \\
\quad L4: L3 + AdaLN-Zero & 0.319$_{\pm\text{0.012}}$ & \textbf{0.234}$_{\pm\text{0.002}}$ & 0.442$_{\pm\text{0.018}}$ & +0.045 \\
\midrule
\multicolumn{5}{@{}l}{\textit{Learned source, I-CFM, and $\beta$-NLL:}} \\
\quad DiT + learned source & 0.318$_{\pm\text{0.011}}$ & 0.241$_{\pm\text{0.002}}$ & 0.568$_{\pm\text{0.017}}$ & +0.171 \\
\textbf{Full BOLDFlow} (AdaLN-Zero) & \textbf{0.326}$_{\pm\text{0.008}}$ & 0.239$_{\pm\text{0.002}}$ & \textbf{0.584}$_{\pm\text{0.017}}$ & \textbf{+0.187} \\
\bottomrule
\end{tabular}
}
\end{table}

\emph{Decoder family.}
With REVE and the spectral branch held fixed, Gaussian-source CFM improves FC Corr over MLP regression, from $0.420$ to $0.461$ with I-CFM or $0.470$ with OT coupling, despite lower T.~Corr and higher MSE (Table~\ref{tab:ablation_decoder}). These alternatives demonstrate a trade-off between connectivity and pointwise accuracy within a shared EEG representation. Full BOLDFlow reaches FC Corr $0.584$ while also improving T.~Corr and MSE over MLP regression, combining gains in network recovery and regional reconstruction.

\emph{Source and velocity design.}
The preferred velocity architecture depends on the source and training configuration. Under fixed-scale OT training, DiT attains higher FC Corr than AdaLN-Zero ($0.521$ versus $0.442$), while AdaLN-Zero achieves the lowest MSE in Table~\ref{tab:ablation_decoder}. Combining input-dependent source scale, auxiliary supervision, and I-CFM improves FC under both architectures and reverses their ordering: AdaLN-Zero reaches $0.584$ and DiT $0.568$. This reversal supports selecting the source, training objective, and velocity architecture jointly for the connectivity endpoint.

\paragraph{Spectral branch and montage.}
\label{app:additional_ablations}
The final-stack spectral-branch ablation reaches FC Corr 0.547 without B2, compared with 0.584 with B2; removing B2 also increases MSE by 0.009. This isolates the contribution of the NeuroBOLT-style spectral stream within the full decoder configuration.

Reduced-montage models were retrained with correct electrode coordinates under the same five-fold protocol, retaining both encoder streams. The 19-channel configuration uses the standard 10--20 subset, and the six-channel configuration uses F3/F4/C3/C4/O1/O2. These six channels retain the original reference. Table~\ref{tab:montage} reports temporal and connectivity recovery for each montage.
\begin{table}[htbp]
\centering
\caption{\textbf{Reduced-montage results.} Point estimates under the five-fold subject-disjoint protocol.}
\label{tab:montage}
\small
\begin{tabular}{@{}lcc@{}}
\toprule
Channels & T.~Corr & FC Corr \\
\midrule
26 & 0.326 & 0.584 \\
19 & 0.305 & 0.518 \\
6 & 0.241 & 0.463 \\
\bottomrule
\end{tabular}
\end{table}
The 19-channel temporal value follows the reported 0.021 drop from the 26-channel configuration. Both metrics decrease as the input montage is reduced.

\paragraph{Output parcellation.}
\label{app:results:parcellation_scaling}
BOLDFlow has the highest FC Corr among the compared methods at 64, 256, and 512 components (Table~\ref{tab:parcellation_degradation_full}), reaching $0.550$ versus NeuroBOLT's $0.433$ at 512 components. Finer parcellations reduce temporal correlation for all compared methods, while BOLDFlow maintains a T.~Corr advantage of approximately $0.05$ over NeuroBOLT at each granularity. Thus, its relative benefit persists as the output representation becomes finer. These targets remain strongly correlated: at 512 components, measured-fMRI effective rank is 7.9 [6.3, 9.7], or 7.2 [5.7, 8.7] after excluding 90 predominantly non-neural components. A 512-specific pairing test is inconclusive; the corresponding DiFuMo-64 control is reported in Appendix~\ref{app:specificity}.
\begin{table}[!htbp]
\centering
\caption{\textbf{Parcellation scaling.} Per-method, per-granularity results on \textsc{NeuroBOLT} dataset. The two rightmost columns report the relative change from DiFuMo-64 to DiFuMo-256 and from DiFuMo-64 to DiFuMo-512: these are descriptive changes rather than a separate ranking criterion. BOLDFlow$^\dagger$ shares the BOLDFlow encoder pipeline but swaps the CFM decoder for an MSE-trained MLP head, corresponding to L0$^\prime$ in Table~\ref{tab:ablation_decoder} at 64 components. Best per metric column in \textbf{bold}.}
\label{tab:parcellation_degradation_full}
\adjustbox{max width=\textwidth}{
\small
\begin{tabular}{@{}llccccc@{}}
\toprule
\textbf{Method} & \textbf{Metric} & \textbf{DiFuMo-64} & \textbf{DiFuMo-256} & \textbf{DiFuMo-512} & \textbf{$\Delta_{\text{rel}}$ (64$\to$256)} & \textbf{$\Delta_{\text{rel}}$ (64$\to$512)} \\
\midrule
\multirow{3}{*}{\textbf{BOLDFlow (ours)}}
 & T.~Corr.~$\uparrow$ & \textbf{0.326}$_{\pm\text{0.008}}$ & \textbf{0.288}$_{\pm\text{0.012}}$ & \textbf{0.256}$_{\pm\text{0.010}}$ & $-$12\% & $-$21\% \\
 & MSE~$\downarrow$    & \textbf{0.239}$_{\pm\text{0.002}}$ & \textbf{0.252}$_{\pm\text{0.002}}$ & \textbf{0.262}$_{\pm\text{0.003}}$ & $+$5\% & $+$10\% \\
 & FC Corr.~$\uparrow$ & \textbf{0.584}$_{\pm\text{0.017}}$ & \textbf{0.620}$_{\pm\text{0.018}}$ & \textbf{0.550}$_{\pm\text{0.020}}$ & $+$6\% & $-$6\% \\
\midrule
\multirow{3}{*}{BOLDFlow$^\dagger$}
 & T.~Corr.~$\uparrow$ & 0.315$_{\pm\text{0.012}}$ & 0.265$_{\pm\text{0.012}}$ & 0.228$_{\pm\text{0.011}}$ & $-$16\% & $-$28\% \\
 & MSE~$\downarrow$    & 0.241$_{\pm\text{0.002}}$ & 0.254$_{\pm\text{0.002}}$ & 0.264$_{\pm\text{0.003}}$ & $+$5\% & $+$10\% \\
 & FC Corr.~$\uparrow$ & 0.420$_{\pm\text{0.017}}$ & 0.435$_{\pm\text{0.019}}$ & 0.424$_{\pm\text{0.022}}$ & $+$4\% & $+$1\% \\
\midrule
\multirow{3}{*}{NeuroBOLT}
 & T.~Corr.~$\uparrow$ & 0.272$_{\pm\text{0.013}}$ & 0.234$_{\pm\text{0.012}}$ & 0.205$_{\pm\text{0.010}}$ & $-$14\% & $-$25\% \\
 & MSE~$\downarrow$    & 0.246$_{\pm\text{0.002}}$ & 0.255$_{\pm\text{0.002}}$ & 0.265$_{\pm\text{0.003}}$ & $+$4\% & $+$8\% \\
 & FC Corr.~$\uparrow$ & 0.428$_{\pm\text{0.014}}$ & 0.427$_{\pm\text{0.018}}$ & 0.433$_{\pm\text{0.020}}$ & 0\% & $+$1\% \\
\bottomrule
\end{tabular}
}
\end{table}

\section{Input Specificity and Trajectory Diagnostics}
\label{app:protocols}
\label{app:specificity}

The input controls evaluate held-out NeuroBOLT recordings under five subject-disjoint folds, covering 22 subjects and 29 scans. They use the sampled-trajectory readout, with the additional ensemble-mean comparison specified below.

\paragraph{Constant-input generator.}
The same architecture is retrained with EEG replaced by zero under the subject-disjoint protocol. Its sampled-trajectory FC Corr is 0.264 versus 0.584 for BOLDFlow. The constant-input model's FC remains similar after trajectory averaging, with a large-ensemble value of 0.255, whereas BOLDFlow reaches 0.471 at $M=200$ in Table~\ref{tab:m_sweep}. A time-invariant conditional mean removes the across-input covariance term, so the population correlation matrix of a residual ensemble with positive component variances is invariant to uniform covariance scaling by $1/M$ for finite $M$. Finite-scan estimates also reflect sampling variability and overlap boundary effects.

\paragraph{Pairing beyond population structure.}
The training-population FC template is removed before comparing correct- and wrong-subject EEG. Correct-pair residual FC correlation is 0.146; the reported 95\% interval for the matched advantage is [0.070, 0.280], and its sign is positive in all five folds. A matched-minus-wrong interaction with the constant-input generator is also positive in the non-residual analysis (interval [0.007, 0.163]); the population-residual observed-minus-null interaction is inconclusive. The pairing contrast evaluates recovery of scan-specific connectivity after removing the shared template, complementing the constant-input comparison and the within-scan alignment test.

\paragraph{Within-scan temporal specificity.}
Dynamic FC is computed in 120-s windows. Aligned EEG outperforms EEG displaced by 180\,s, with a reported interval for the contrast of [0.016, 0.041]. The correct-versus-different-subject dynamic contrast has interval [0.058, 0.172]. Subjects are the resampling unit for these temporal-window statistics. The contrasts quantify sensitivity to subject pairing and alignment within the observed recordings.

\paragraph{Fixed-covariance control.}
This control replaces BOLDFlow's learned residual structure with Gaussian noise of one full covariance per fold, calibrated on validation data and added to the ensemble-mean prediction, followed by the same overlap aggregation and sampled-trajectory readout. On a separate set of trained checkpoints, where BOLDFlow reaches FC Corr $0.655$, the control reaches $0.609$. BOLDFlow samples also retain more population-residual FC ($+0.024$, 95\% interval $[0.009,0.041]$) and more window-wise dynamic FC ($+0.010$, $[0.001,0.019]$). A fixed covariance therefore recovers much of the connectivity structure, while the remaining gap reflects EEG-dependent covariance that it cannot reproduce.

\paragraph{Full held-out trajectory audit.}
\label{app:trajectory_audit}
We drew 200 trajectories per held-out EEG input across five folds (29 scans, 22 subjects), evaluated individual generated samples, and bootstrapped subjects. Table~\ref{tab:trajectory_audit} distinguishes nonzero conditional diversity from matching the target's temporal distribution. Effective rank summarizes how covariance is distributed across eigenmodes.

\begin{table}[htbp]
\centering
\caption{\textbf{Diversity and calibration diagnostics.} Brackets are reported subject-bootstrap 95\% intervals. Sample/target variance and FC-effective-rank ratios equal one when the corresponding statistics match.}
\label{tab:trajectory_audit}
\small
\begin{tabular}{@{}p{0.57\linewidth}l@{}}
\toprule
Diagnostic & Result \\
\midrule
Terminal/source RMS spread & 0.383 [0.362, 0.405] \\
Prior scales at numerical floor & 0.0\% \\
Pairwise sample RMS / target SD & 0.340 [0.323, 0.360] \\
Conditional-covariance effective rank & 31.6/64 \\
Conditional effective rank / dimension & 0.494 [0.472, 0.517] \\
Sample/target temporal variance & 0.274 [0.217, 0.343] \\
Sample/target across-component variance & 0.177 [0.148, 0.212] \\
Sample/target FC effective rank & 0.643 [0.520, 0.805] \\
In-band spectral total-variation distance & 0.095 [0.077, 0.116] \\
Lag-1 autocorrelation: generated / measured & 0.557 / 0.810 \\
Power above 0.15\,Hz: generated / measured & 13.0\% / 0.1\% \\
\bottomrule
\end{tabular}
\end{table}

The outputs have multidimensional conditional spread, compressed amplitudes and network spectra, and lower temporal autocorrelation than the targets. Pearson FC is invariant to a constant positive rescaling of each component, allowing amplitude and correlation structure to be assessed separately.

\paragraph{Filtering control.}
Generated series were low-pass filtered at 0.15\,Hz, the band limit already present in the measured targets, before recomputing FC across the same held-out scans. The reported changes in both the single-draw and ensemble analyses have intervals containing zero and exclude a loss greater than 0.014 despite removal of 13.0\% of generated power. This quantifies the stability of the FC result under matching of the target frequency band. A 0.01--0.15\,Hz bandpass was also examined, but additionally removes slow content from both series and addresses a different target statistic.

\section{Uncertainty and Connectivity Quality Control}
\label{app:uq_details}

\paragraph{Output spread and scalar recalibration.}
For $M=50$ independent trajectory realizations, define $\hat\mu_{t,r}=M^{-1}\sum_m\hat y^{(m)}_{t,r}$ and
\[
s_{t,r}=\left(\frac{1}{M-1}\sum_m(\hat y^{(m)}_{t,r}-\hat\mu_{t,r})^2\right)^{1/2}.
\]
For native ensemble UQ, the prediction center is $\hat\mu_{t,r}$ and the uncertainty readout is $\alpha s_{t,r}$, with $\alpha$ fitted on validation residuals.  At nominal level $q$, a Gaussian marginal interval is
\[
I_{t,r}(q)=\left[\hat\mu_{t,r}-z_{(1+q)/2}\alpha s_{t,r},\ \hat\mu_{t,r}+z_{(1+q)/2}\alpha s_{t,r}\right],
\]
where $z_p$ is the standard-normal quantile. Coverage is the fraction of evaluated targets inside the corresponding interval; Spearman correlation ranks absolute residuals against uncertainty scores. The raw and scalar-recalibrated ensemble use the same prediction center, so positive scaling changes coverage but not rankings.

Table~\ref{tab:uq_comparison} reports error ranking, calibration error, and nominal 95\% interval coverage. Coverage evaluates interval width against observed residuals, while error ranking evaluates the ordering of predictions by uncertainty.

The raw ensemble covers 38.5\% of targets at the nominal 95\% level, increasing to 94.8\% after scalar recalibration. Combining the ranks supplied by native spread and last-layer Laplace raises the ranking score to 0.225, compared with 0.155 and 0.195 for the individual estimates.

\paragraph{Edge-error selection.}
The held-out ensemble-spread analysis ranks errors at FC-edge, component, and time-point levels, with positive associations in each fold and Holm-significant reported tests. Selecting the least-uncertain half of FC edges reduces error by 6.9\% [2.0\%, 11.5\%] relative to selecting a random half. The retention fraction is fixed at one half for this comparison.

\paragraph{Fixed-scale comparisons and ensemble diversity.}
\label{app:uq:diversity}
On the fixed-$\sigma$ pipeline, source noise, MC-Dropout, and deep ensembles provide weak error ranking, with Spearman correlations between $0.005$ and $0.045$; the heteroscedastic head lowers T.~Corr from $0.321$ to $0.276$ (Table~\ref{tab:uq_comparison}). Table~\ref{tab:contraction_priors} examines how source variation survives transport. Across 512 validation windows, the learned-source configuration retains $29\%$ of source spread, compared with $7\%$ for the fixed-scale configuration at its training scale, with terminal standard deviations of $0.092$ and $0.007$, respectively. Increasing the fixed source scale only at inference retains more spread but lowers T.~Corr. This validation-window diagnostic measures mean coordinatewise standard deviation; the held-out trajectory audit in Table~\ref{tab:trajectory_audit} separately reports RMS spread over full recordings. The diagnostics characterize retained variation, while Table~\ref{tab:uq_comparison} evaluates error ranking and calibration.
\begin{table}[!htbp]
\centering
\caption{\textbf{Source-spread preservation through the ODE flow on \textsc{NeuroBOLT}} (DiFuMo-64, $M{=}20$ source samples per window, ensemble std averaged over 64 ROIs and 512 validation windows). \textit{Fixed-$\sigma$ prior}: the source is fixed as $\mathcal{N}(\boldsymbol{\mu}_{\psi,\phi}, \sigma_{\mathrm{src}}^2 \mathbf{I})$ with $\sigma_{\mathrm{src}}$ a hyperparameter; $\sigma_{\mathrm{src}}{=}0.1$ is the training regime, larger values are tested only at inference. \textit{Distributional prior}: BOLDFlow's learned per-sample $\boldsymbol{\sigma}_\phi(\mathbf{x})$ supervised by $\beta$-NLL replaces the hyperparameter schedule. \textit{Spread preserved} $:= \mathrm{std}(\tau{=}1)/\mathrm{std}(\tau{=}0)$. Off-regime $\sigma_{\mathrm{src}}$ values preserve more source spread, but the velocity field was never trained at those regimes and per-TR T.~Corr drops accordingly.}
\label{tab:contraction_priors}
\adjustbox{max width=\textwidth}{
\small
\begin{tabular}{@{}lcccc@{}}
\toprule
\textbf{Prior configuration} & \textbf{std($\tau{=}0$)} & \textbf{std($\tau{=}1$)} & \textbf{Spread preserved} & \textbf{T.~Corr} \\
\midrule
Fixed-$\sigma$, $\sigma_{\mathrm{src}}{=}0.1$ (training regime) & 0.100 & 0.007$_{\pm\text{0.001}}$ & 0.07$_{\pm\text{0.01}}$ & 0.321$_{\pm\text{0.012}}$ \\
Fixed-$\sigma$, $\sigma_{\mathrm{src}}{=}0.3$ (off-regime) & 0.300 & 0.040$_{\pm\text{0.003}}$ & 0.13$_{\pm\text{0.01}}$ & 0.298$_{\pm\text{0.013}}$ \\
Fixed-$\sigma$, $\sigma_{\mathrm{src}}{=}0.5$ (off-regime) & 0.500 & 0.105$_{\pm\text{0.008}}$ & 0.21$_{\pm\text{0.02}}$ & 0.262$_{\pm\text{0.013}}$ \\
Fixed-$\sigma$, $\sigma_{\mathrm{src}}{=}1.0$ (off-regime) & 1.000 & 0.305$_{\pm\text{0.020}}$ & 0.30$_{\pm\text{0.02}}$ & 0.187$_{\pm\text{0.014}}$ \\
\midrule
Distributional prior (learned $\boldsymbol{\sigma}_\phi$) & 0.314$_{\pm\text{0.018}}$ & 0.092$_{\pm\text{0.007}}$ & 0.29$_{\pm\text{0.02}}$ & 0.326$_{\pm\text{0.011}}$ \\
\bottomrule
\end{tabular}
}
\end{table}

\paragraph{Regional and temporal associations.}
This anatomical audit uses a 56-cortical/5-deep-gray grouping, distinct from the fixed 55-component cortical mask used for the primary FC metric. Across these 61 neural DiFuMo-64 components, spread is higher in the five deep-gray/cerebellar components than in the 56 cortical components (0.138 versus 0.117). Spread also increases with temporal roughness of measured BOLD; rank-partialling target standard deviation strengthens the reported associations. The association with 0.08--0.15\,Hz power is not significant under the permutation test. These associations characterize regional differences in predictive spread under paired EEG--BOLD supervision.

\section{Network Analyses, Cross-Session Personalization, and Cross-Dataset Transfer}
\label{app:qualitative}
\label{app:results:fc_recovery}

\paragraph{Group-level FC visualization.}
Per-scan FC matrices are transformed entrywise to Fisher-$z$, averaged across 29 held-out scans, and transformed back. Edge density is the fraction of possible undirected connections retained in a thresholded graph~\citep{achard2007}. Figure~\ref{fig:fc_recovery} displays the 100 largest absolute measured-FC edges, approximately 5\% of the 2016 possible DiFuMo-64 edges. An edge is recovered if it also appears in the prediction's top 100. This descriptive figure uses the full 64-component matrix; the headline FC Corr uses the fixed 55-component cortical evaluation mask. Cortical network labels organize the display. Per-network similarities summarize edges incident to each network and describe group-level structure.

\paragraph{Community recovery.}
\label{app:qualitative:community}
Predicted and measured FC matrices are thresholded at matched 5\% density. Louvain community detection uses resolution $\gamma=1$, and adjusted Rand index compares the resulting partitions, averaged over held-out scans (Table~\ref{tab:community_match_appendix}). BOLDFlow achieves ARI $0.301$, compared with $0.118$ for joint-MSE and $0.068$ for per-ROI NeuroBOLT. With the number of retained connections held fixed, the higher ARI indicates that their placement organizes regions into communities closer to those in measured fMRI. This complements the edge-recovery analysis in Figure~\ref{fig:fc_recovery} by evaluating how the recovered connections partition the network.
\begin{table}[!htbp]
\centering
\caption{\textbf{Louvain community-structure preservation on predicted FC} (\textsc{NeuroBOLT}, DiFuMo-64). Both predicted and ground-truth FC matrices are thresholded at matched edge density (top 5\%); Louvain community detection is run on each with resolution $\gamma{=}1$; the adjusted Rand index (ARI) measures partition agreement, averaged across held-out scans. ARI $=0$ corresponds to partition agreement at chance level by construction.}
\label{tab:community_match_appendix}
\small
\begin{tabular}{@{}lc@{}}
\toprule
\textbf{FC source} & \textbf{ARI (predicted vs.\ true)~$\uparrow$} \\
\midrule
BOLDFlow & 0.301$_{\pm\text{0.025}}$ \\
NeuroBOLT & 0.118$_{\pm\text{0.015}}$ \\
NeuroBOLT$\dagger$ & 0.068$_{\pm\text{0.011}}$ \\
\bottomrule
\end{tabular}
\end{table}

\paragraph{Identification within predicted connectomes.}
\label{app:qualitative:fingerprint}
Each scan is split into two non-overlapping halves. First-half predicted FC is matched against second-half predicted FC by upper-triangle Pearson correlation, and the direction is reversed for the symmetrized score. The pool contains 22 participants; chance is $1/22$. Table~\ref{tab:fingerprint_appendix} compares identification accuracy from predicted scan halves with the measured-to-measured reference. BOLDFlow reaches $84.1\%$, versus $72.7\%$ for joint-MSE and $70.5\%$ for per-ROI NeuroBOLT, indicating more stable individual network signatures across predicted scan halves.
\begin{table}[!htbp]
\centering
\caption{\textbf{Subject identification accuracy from predicted functional-connectivity matrices} (\textsc{NeuroBOLT}, $N{=}22$ held-out subjects, chance $=1/22\approx 4.5\%$). For each subject, the fMRI scan is split into two non-overlapping halves; FC is computed on each half (predicted-to-predicted within each model, measured-to-measured for the reference); top-1 identification matches each subject's first half against the pool of all subjects' second halves via Pearson correlation of the upper-triangular FC entries (symmetrised over query/target directions).}
\label{tab:fingerprint_appendix}
\small
\begin{tabular}{@{}lcc@{}}
\toprule
\textbf{Source of FC matrices} & \textbf{Top-1 accuracy~$\uparrow$} & \textbf{Chance-adjusted} \\
\midrule
Measured FC halves (reference) & 90.9\% & $\times 20.0$ \\
BOLDFlow predicted FC & 84.1\% & $\times 18.5$ \\
NeuroBOLT predicted FC & 72.7\% & $\times 16.0$ \\
NeuroBOLT$\dagger$ per-ROI predicted FC & 70.5\% & $\times 15.5$ \\
\bottomrule
\end{tabular}
\end{table}

\paragraph{Cross-session personalization.}
\label{app:personalization}
The seven two-scan subjects are evaluated in both adaptation/test directions (14 directions). Each starting checkpoint comes from the outer fold excluding that subject, so neither scan entered its original training. We freeze the EEG feature path (REVE, spectral stream, and fusion), adapt the velocity decoder and, when selected, its prior head on one scan, and evaluate on the other. A held-out tail of the adaptation scan, separated by a 10-frame gap, controls early stopping. Learning rate and adaptation scope are selected by leave-one-subject-out cross-fitting over the other six participants.

Zero-shot FC Corr on these subjects is 0.570. Personalization improves FC in all 14 directions, with a subject-clustered interval for the improvement of [0.077, 0.293]. Temporal correlation changes from 0.322 to 0.331 and MSE from 0.239 to 0.237, without a clear change under the reported uncertainty intervals. The improvement is evaluated on the independent test scan after adaptation on the subject's other recording.

\paragraph{Cross-dataset transfer.}
In a preliminary test with one training seed, BOLDFlow trained on OpenNeuroSleep alone (22 shared channels) and evaluated on NeuroBOLT without fine-tuning reaches FC Corr $0.528\pm0.108$ across folds, above the in-domain NeuroBOLT and UnEBOLT results in Table~\ref{tab:main_comparison}, while T.~Corr drops to $0.130$. Connectivity structure therefore transfers across scanners and brain states more readily than pointwise timing.

\paragraph{Regional accuracy and the thalamus.}
\label{app:results:per_roi}
Table~\ref{tab:per_roi_full} reports per-component temporal correlations, with BOLDFlow improving over per-ROI NeuroBOLT in 52 of the 56 cortical components and two of the five deep-gray/cerebellar components. The regional pattern favors BOLDFlow across most cortical targets, while per-ROI NeuroBOLT retains an advantage in the thalamus and both cerebellar components. The per-region NeuroBOLT thalamic correlation is 0.317 versus 0.216 for BOLDFlow. A joint-output NeuroBOLT control reaches 0.210, close to BOLDFlow. This supports a role for per-region specialization in the relative gap.  Measured thalamic lag-1 autocorrelation is 0.763 versus 0.818 for cortex, a post-hoc association.

\begin{table}[!htbp]
\centering
\caption{\textbf{Per-ROI prediction quality} on \textsc{NeuroBOLT} (DiFuMo-64, inter-subject 5-fold CV). BOLDFlow predicts all 64~ROIs jointly; NeuroBOLT$\dagger$ trains one model per ROI. Temporal correlation (Pearson $r$) averaged across folds. $\Delta > 0$: BOLDFlow outperforms. Best per ROI in \textbf{bold}. $^{\ast}$Non-neural component.}
\label{tab:per_roi_full}
\adjustbox{max width=\textwidth}{
\scriptsize
\begin{tabular}{@{}lccrl@{}}
\toprule
\textbf{ROI} & \textbf{BOLDFlow} $\uparrow$ & \textbf{NeuroBOLT$\dagger$} $\uparrow$ & $\boldsymbol{\Delta}$ & \textbf{Network} \\
\midrule
Superior parts of Postcentral and Precentral gyri & \textbf{0.434}$_{\pm\text{0.014}}$ & 0.365$_{\pm\text{0.015}}$ & +0.069 & SomMot \\
Inferior occipital gyrus & \textbf{0.432}$_{\pm\text{0.012}}$ & 0.346$_{\pm\text{0.017}}$ & +0.086 & Vis \\
Calcarine cortex posterior & \textbf{0.423}$_{\pm\text{0.013}}$ & 0.355$_{\pm\text{0.012}}$ & +0.068 & Vis \\
Callosomarginal sulcus & \textbf{0.420}$_{\pm\text{0.013}}$ & 0.376$_{\pm\text{0.014}}$ & +0.044 & SalVAttn \\
Superior parietal lobule anterior & \textbf{0.419}$_{\pm\text{0.014}}$ & 0.355$_{\pm\text{0.017}}$ & +0.064 & DorsAttn \\
Paracentral gyrus RH & \textbf{0.414}$_{\pm\text{0.015}}$ & 0.353$_{\pm\text{0.015}}$ & +0.061 & SomMot \\
Precuneus superior & \textbf{0.413}$_{\pm\text{0.016}}$ & 0.343$_{\pm\text{0.016}}$ & +0.070 & DorsAttn \\
Paracentral lobule superior & \textbf{0.412}$_{\pm\text{0.019}}$ & 0.343$_{\pm\text{0.017}}$ & +0.069 & SomMot \\
Superior occipital gyrus & \textbf{0.412}$_{\pm\text{0.008}}$ & 0.337$_{\pm\text{0.011}}$ & +0.075 & Vis \\
Cuneus & \textbf{0.411}$_{\pm\text{0.011}}$ & 0.339$_{\pm\text{0.009}}$ & +0.072 & Vis \\
Calcarine sulcus anterior & \textbf{0.410}$_{\pm\text{0.009}}$ & 0.353$_{\pm\text{0.009}}$ & +0.057 & Vis \\
Heschl's gyrus & 0.409$_{\pm\text{0.017}}$ & \textbf{0.410}$_{\pm\text{0.012}}$ & $-$0.001 & SomMot \\
Central sulcus & \textbf{0.408}$_{\pm\text{0.015}}$ & 0.346$_{\pm\text{0.012}}$ & +0.062 & SomMot \\
Lingual gyrus & \textbf{0.407}$_{\pm\text{0.011}}$ & 0.334$_{\pm\text{0.014}}$ & +0.073 & Vis \\
Lingual gyrus anterior & \textbf{0.403}$_{\pm\text{0.011}}$ & 0.368$_{\pm\text{0.008}}$ & +0.035 & Vis \\
Parieto-occipital sulcus middle & \textbf{0.398}$_{\pm\text{0.011}}$ & 0.343$_{\pm\text{0.009}}$ & +0.055 & Vis \\
Postcentral gyrus LH & \textbf{0.395}$_{\pm\text{0.016}}$ & 0.327$_{\pm\text{0.014}}$ & +0.068 & SomMot \\
Planum temporale & \textbf{0.393}$_{\pm\text{0.016}}$ & 0.379$_{\pm\text{0.012}}$ & +0.014 & SomMot \\
Descending occipital gyrus & \textbf{0.389}$_{\pm\text{0.009}}$ & 0.312$_{\pm\text{0.012}}$ & +0.077 & Vis \\
Fusiform gyrus posterior & \textbf{0.383}$_{\pm\text{0.013}}$ & 0.275$_{\pm\text{0.010}}$ & +0.108 & Vis \\
Superior parietal lobule & \textbf{0.382}$_{\pm\text{0.013}}$ & 0.308$_{\pm\text{0.018}}$ & +0.074 & DorsAttn \\
Precuneus anterior & \textbf{0.379}$_{\pm\text{0.015}}$ & 0.332$_{\pm\text{0.018}}$ & +0.047 & DorsAttn \\
Lateral occipital cortex & \textbf{0.378}$_{\pm\text{0.012}}$ & 0.306$_{\pm\text{0.015}}$ & +0.072 & Vis \\
Paracentral lobule & \textbf{0.378}$_{\pm\text{0.021}}$ & 0.324$_{\pm\text{0.011}}$ & +0.054 & SomMot \\
Precentral gyrus medial & \textbf{0.369}$_{\pm\text{0.023}}$ & 0.367$_{\pm\text{0.018}}$ & +0.002 & SomMot \\
Superior occipital sulcus & \textbf{0.366}$_{\pm\text{0.013}}$ & 0.296$_{\pm\text{0.014}}$ & +0.070 & DorsAttn \\
Superior parietal lobule posterior & \textbf{0.364}$_{\pm\text{0.011}}$ & 0.277$_{\pm\text{0.010}}$ & +0.087 & DorsAttn \\
Parieto-occipital sulcus anterior & \textbf{0.362}$_{\pm\text{0.009}}$ & 0.308$_{\pm\text{0.011}}$ & +0.054 & DMN \\
Postcentral gyrus inferior & \textbf{0.361}$_{\pm\text{0.018}}$ & 0.326$_{\pm\text{0.012}}$ & +0.035 & SomMot \\
Occipital pole & \textbf{0.351}$_{\pm\text{0.015}}$ & 0.280$_{\pm\text{0.010}}$ & +0.071 & Vis \\
Precentral gyrus superior & \textbf{0.344}$_{\pm\text{0.018}}$ & 0.293$_{\pm\text{0.018}}$ & +0.051 & DorsAttn \\
Planum polare & 0.343$_{\pm\text{0.021}}$ & \textbf{0.356}$_{\pm\text{0.013}}$ & $-$0.013 & SalVAttn \\
Cingulate gyrus mid-anterior & 0.326$_{\pm\text{0.021}}$ & \textbf{0.345}$_{\pm\text{0.017}}$ & $-$0.019 & SalVAttn \\
Supramarginal gyrus & \textbf{0.323}$_{\pm\text{0.020}}$ & 0.294$_{\pm\text{0.011}}$ & +0.029 & SalVAttn \\
Middle frontal gyrus anterior & \textbf{0.321}$_{\pm\text{0.017}}$ & 0.268$_{\pm\text{0.020}}$ & +0.053 & SalVAttn \\
Superior temporal sulcus with angular gyrus & \textbf{0.306}$_{\pm\text{0.011}}$ & 0.267$_{\pm\text{0.008}}$ & +0.039 & DMN \\
Superior rostral gyrus & \textbf{0.300}$_{\pm\text{0.015}}$ & 0.248$_{\pm\text{0.014}}$ & +0.052 & DMN \\
Transverse sinus$^{\ast}$ & \textbf{0.300}$_{\pm\text{0.013}}$ & 0.249$_{\pm\text{0.020}}$ & +0.051 & Subcort \\
Parieto-occipital sulcus superior & \textbf{0.298}$_{\pm\text{0.011}}$ & 0.228$_{\pm\text{0.016}}$ & +0.070 & Cont \\
Inferior frontal sulcus & \textbf{0.298}$_{\pm\text{0.012}}$ & 0.235$_{\pm\text{0.014}}$ & +0.063 & Cont \\
Middle temporal gyrus & \textbf{0.294}$_{\pm\text{0.012}}$ & 0.249$_{\pm\text{0.012}}$ & +0.045 & DMN \\
Insula antero-superior & \textbf{0.292}$_{\pm\text{0.013}}$ & 0.220$_{\pm\text{0.021}}$ & +0.072 & SalVAttn \\
Inferior frontal gyrus & \textbf{0.291}$_{\pm\text{0.016}}$ & 0.243$_{\pm\text{0.016}}$ & +0.048 & Cont \\
Superior frontal sulcus & \textbf{0.287}$_{\pm\text{0.016}}$ & 0.247$_{\pm\text{0.020}}$ & +0.040 & DMN \\
Superior frontal gyrus medial & \textbf{0.286}$_{\pm\text{0.018}}$ & 0.216$_{\pm\text{0.022}}$ & +0.070 & SalVAttn \\
Dorsomedial prefrontal cortex antero-superior & \textbf{0.286}$_{\pm\text{0.013}}$ & 0.235$_{\pm\text{0.021}}$ & +0.051 & DMN \\
Cingulate cortex posterior & \textbf{0.284}$_{\pm\text{0.010}}$ & 0.222$_{\pm\text{0.015}}$ & +0.062 & DMN \\
Cingulate gyrus mid-posterior & \textbf{0.278}$_{\pm\text{0.010}}$ & 0.230$_{\pm\text{0.015}}$ & +0.048 & DMN \\
Middle frontal gyrus & \textbf{0.276}$_{\pm\text{0.011}}$ & 0.218$_{\pm\text{0.014}}$ & +0.058 & Cont \\
Intraparietal sulcus LH & \textbf{0.274}$_{\pm\text{0.012}}$ & 0.220$_{\pm\text{0.015}}$ & +0.054 & DorsAttn \\
Fusiform gyrus & 0.274$_{\pm\text{0.015}}$ & \textbf{0.290}$_{\pm\text{0.014}}$ & $-$0.016 & Cortical \\
Superior frontal gyrus & \textbf{0.265}$_{\pm\text{0.012}}$ & 0.213$_{\pm\text{0.019}}$ & +0.052 & DMN \\
Anterior Cingulate Cortex & \textbf{0.264}$_{\pm\text{0.012}}$ & 0.244$_{\pm\text{0.017}}$ & +0.020 & DMN \\
Angular gyrus inferior & \textbf{0.253}$_{\pm\text{0.008}}$ & 0.221$_{\pm\text{0.014}}$ & +0.032 & DMN \\
Intraparietal sulcus RH & \textbf{0.246}$_{\pm\text{0.012}}$ & 0.189$_{\pm\text{0.016}}$ & +0.057 & Cont \\
Cerebellum I-V & 0.239$_{\pm\text{0.022}}$ & \textbf{0.297}$_{\pm\text{0.018}}$ & $-$0.058 & Subcort \\
Intraparietal sulcus & \textbf{0.233}$_{\pm\text{0.012}}$ & 0.185$_{\pm\text{0.015}}$ & +0.048 & Cont \\
Thalamus & 0.216$_{\pm\text{0.015}}$ & \textbf{0.317}$_{\pm\text{0.013}}$ & $-$0.101 & Subcort \\
Superior fornix and isthmus$^{\ast}$ & 0.207$_{\pm\text{0.025}}$ & \textbf{0.215}$_{\pm\text{0.019}}$ & $-$0.008 & Subcort \\
Putamen & \textbf{0.205}$_{\pm\text{0.025}}$ & 0.200$_{\pm\text{0.025}}$ & +0.005 & Subcort \\
Angular gyrus superior & \textbf{0.195}$_{\pm\text{0.008}}$ & 0.175$_{\pm\text{0.011}}$ & +0.020 & DMN \\
Caudate & \textbf{0.186}$_{\pm\text{0.013}}$ & 0.185$_{\pm\text{0.013}}$ & +0.001 & Subcort \\
Cerebellum Crus II & 0.143$_{\pm\text{0.012}}$ & \textbf{0.210}$_{\pm\text{0.018}}$ & $-$0.067 & Subcort \\
ventricles$^{\ast}$ & 0.026$_{\pm\text{0.015}}$ & \textbf{0.071}$_{\pm\text{0.011}}$ & $-$0.045 & Subcort \\
\midrule
\textit{All 64 ROIs} & 0.326 & 0.284 & +0.042 & \\
\textit{61 neural ROIs} & 0.333 & 0.289 & +0.044 & \\
\bottomrule
\end{tabular}
}
\end{table}

\begin{figure}[p]
\centering
\includegraphics[width=\textwidth]{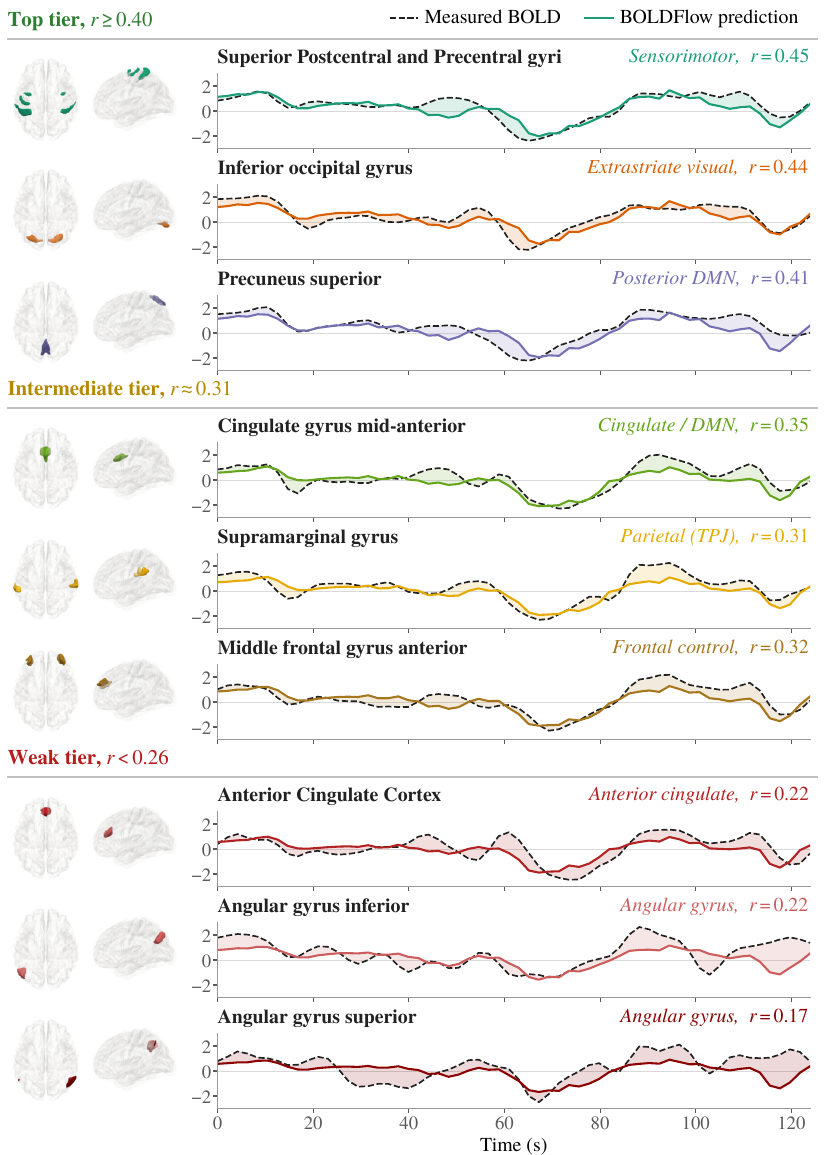}
\caption{\textbf{Representative regional predictions on a held-out NeuroBOLT subject.} Each row shows a 126-s excerpt (60 TRs) of one DiFuMo component, located on the inset brain maps. Dashed lines show measured BOLD, solid lines the BOLDFlow prediction, and shading marks their difference. Components are grouped into three tiers by $r$, the Pearson correlation between prediction and measured BOLD over the full held-out scan rather than over the excerpt shown. The full trajectory-distribution audit is reported separately in Table~\ref{tab:trajectory_audit}.}
\label{fig:qualitative_fullpage}
\end{figure}

\paragraph{Representative time courses.}
\label{app:qualitative:timeseries}
Figure~\ref{fig:qualitative_fullpage} shows nine components in a held-out subject. The examples illustrate variation in temporal agreement across components, complementing the multi-sample audit in Table~\ref{tab:trajectory_audit}.

\clearpage
\section{Covariance of Conditional Predictions}
\label{app:expressivity}

\paragraph{Proof of Proposition~\ref{prop:mse_covariance}.}
For a BOLD vector $\mathbf y$ with finite second moment, EEG information $\mathcal E$, and a square-integrable predictor $f(\mathcal E)$,
\[
\mathbb E\|\mathbf y-f(\mathcal E)\|^2=
\mathbb E\operatorname{tr}\operatorname{Cov}(\mathbf y\mid\mathcal E)
+\mathbb E\|f(\mathcal E)-\mathbb E[\mathbf y\mid\mathcal E]\|^2.
\]
The second term vanishes exactly at the conditional mean almost surely~\citep{bishop2006prml}. Applying the law of total covariance yields
\[
\operatorname{Cov}(\mathbf y)=A+B,\qquad
\operatorname{Cov}(f^\star(\mathcal E))=B,\qquad A\succeq0.
\]
For the same conditioning information $\mathcal E$, this conclusion holds componentwise: independently fitted per-region population MSE optima form the same vector of conditional means as the joint optimum. Joint fitting can change finite-sample estimation through shared inductive biases; both population optima retain covariance $B$.

With positive diagonal variances, correlation normalization gives $\mathcal R(B)$ and $\mathcal R(A+B)$. Provided their upper-triangle vectors have nonzero variance, their Pearson similarity is $\rho_{\mathrm{CM}}$. By equality in Cauchy--Schwarz, $\rho_{\mathrm{CM}}=1$ exactly when one centered vector is a positive multiple of the other, or equivalently when their uncentered vectors are related by a positive affine transformation. Consequently, $\rho_{\mathrm{CM}}<1$ precisely when the two upper-triangle vectors are not related by a positive affine transformation. This condition concerns the pattern of normalized edge correlations, whereas $A\succeq0$ describes the omitted covariance. \hfill$\square$

\paragraph{Scope of the result.}
The proposition characterizes the exact population MSE optimum. Empirical regressors estimate that target with finite data and model capacity, while the large-ensemble readout estimates the fitted generative model's conditional mean. The experiments compare these fitted predictors directly.

The population in this decomposition must also be specified. Covariance pooled over participants includes between-participant effects that are absent from a within-scan covariance. For scan-level claims, the identities apply to the distribution relevant to that scan, or require assumptions connecting a pooled conditional model to it. Our empirical FC metric is computed within each scan.

\paragraph{Proof of Corollary~\ref{cor:sampled_fc}.}
Let $\mathcal E$ collect the EEG windows contributing to an aggregated per-TR prediction. For a sampled output $\hat{\mathbf y}$, define
\[
A_\Omega=\mathbb E_{\mathcal E}\operatorname{Cov}_\Omega(\hat{\mathbf y}\mid\mathcal E),\qquad
B_\Omega=\operatorname{Cov}_{\mathcal E}(\mathbb E_\Omega[\hat{\mathbf y}\mid\mathcal E]).
\]
The law of total covariance gives $\operatorname{Cov}(\hat{\mathbf y})=A_\Omega+B_\Omega$. For $M$ conditionally independent repetitions,
\[
\operatorname{Cov}_\Omega\left(\frac1M\sum_{m=1}^M\hat{\mathbf y}^{(m)}\mid\mathcal E\right)
=\frac{1}{M}\operatorname{Cov}_\Omega(\hat{\mathbf y}\mid\mathcal E),
\]
while the conditional mean is unchanged. Applying total covariance again yields Eq.~\eqref{eq:ensemble_covariance} exactly. For a stationary ergodic sequence with finite second moments, the ergodic theorem applied to first and second moments gives convergence of empirical covariance to the corresponding model marginal covariance. These convergence statements assume stationarity and ergodicity and allow temporal dependence. \hfill$\square$

\paragraph{Overlap and conditional calibration.}
If $K_t$ blocks contribute to a TR, its conditional covariance is
\[
\operatorname{Cov}(\hat{\mathbf y}^{\mathrm{agg}}_t\mid\mathcal E)
=\frac{1}{K_t^2}\sum_{k,\ell}
\operatorname{Cov}(\hat{\mathbf y}^{(k)}_t,\hat{\mathbf y}^{(\ell)}_t\mid\mathcal E).
\]
Independent anchor draws remove cross-anchor conditional terms, but the remaining variances depend on the block positions and EEG contexts. Averaging this conditional covariance over $\mathcal E$ gives $A_\Omega$ in Corollary~\ref{cor:sampled_fc}. Matching the aggregated prediction's conditional first and second moments to those of $\mathbf y$ given the same $\mathcal E$ yields $(A_\Omega,B_\Omega)=(A,B)$.

\paragraph{Prediction readout at fixed checkpoints.}
\label{app:expressivity:m_sweep}
Table~\ref{tab:m_sweep} holds model weights and EEG inputs fixed and averages sampled trajectories \emph{before} computing FC, following the ensemble-mean estimator in Corollary~\ref{cor:sampled_fc}.

\begin{table}[!htbp]
  \centering
  \caption{\textbf{Effect of trajectory averaging at fixed checkpoints.} BOLDFlow on
  \textsc{NeuroBOLT}, DiFuMo-64. Five-fold inter-subject CV with 3 seeds
  per fold (mean$\,\pm\,$std across the 15 runs). At $M{=}1$, one sampled block per anchor is overlap-averaged to each TR. At $M{>}1$, the pointwise mean of $M$ independently sampled trajectories is evaluated on all three metrics, including FC computed from that mean trajectory. EEG inputs are fixed throughout the sweep. NeuroBOLT joint-MSE regression provides the reference comparison. Best displayed values per metric are in bold, including ties.}
  \label{tab:m_sweep}
  \small
  \begin{tabular}{@{}lccc@{}}
  \toprule
  \textbf{Predictor} & \textbf{FC\,Corr.\,$\uparrow$} & \textbf{T.\,Corr.\,$\uparrow$} & \textbf{MSE $\downarrow$} \\
  \midrule
  Sampled-trajectory ($M{=}1$)
    & \textbf{0.584}$_{\pm 0.017}$ & 0.326$_{\pm 0.008}$ & 0.239$_{\pm 0.002}$ \\
  Ensemble-mean $M{=}5$
    & 0.521$_{\pm 0.013}$ & 0.334$_{\pm 0.007}$ & 0.234$_{\pm 0.002}$ \\
  Ensemble-mean $M{=}10$
    & 0.498$_{\pm 0.011}$ & 0.336$_{\pm 0.006}$ & 0.232$_{\pm 0.002}$ \\
  Ensemble-mean $M{=}25$
    & 0.482$_{\pm 0.010}$ & 0.337$_{\pm 0.005}$ & 0.231$_{\pm 0.002}$ \\
  Ensemble-mean $M{=}50$
    & 0.475$_{\pm 0.009}$ & \textbf{0.338}$_{\pm 0.005}$ & \textbf{0.230}$_{\pm 0.002}$ \\
  Ensemble-mean $M{=}200$
    & 0.471$_{\pm 0.008}$ & \textbf{0.338}$_{\pm 0.005}$ & \textbf{0.230}$_{\pm 0.002}$ \\
  \midrule
  \emph{Reference: NeuroBOLT (joint MSE)}
    & 0.428$_{\pm 0.014}$ & 0.272$_{\pm 0.013}$ & 0.246$_{\pm 0.002}$ \\
  \bottomrule
  \end{tabular}
\end{table}

From $M=1$ to $M=200$, T.~Corr improves from $0.326$ to $0.338$ and MSE falls from $0.239$ to $0.230$, while FC Corr decreases from $0.584$ to $0.471$. Averaging attenuates model residual covariance by $1/M$, as characterized in Corollary~\ref{cor:sampled_fc}. The observed trade-off favors sampled trajectories for connectivity and the ensemble mean for pointwise reconstruction. At $M=200$, FC remains above joint-output NeuroBOLT's $0.428$, so the trained model retains a connectivity advantage alongside the additional benefit of sampling.

Averaging FC estimates from separate trajectories is a different operation and does not algebraically remove the within-trajectory covariance in the same way. Likewise, pooling model first and second moments would define another estimator. Repeated draws can provide an uncertainty estimate through their spread while retaining the sampled FC readout. Appendices~\ref{app:trajectory_audit} and~\ref{app:qualitative:timeseries} provide the accompanying trajectory diagnostics and example reconstructions.

\section{Extended Related Work}
\label{app:extended_related}

\paragraph{Regional prediction and EEG representations.}
Regional EEG-to-BOLD models include interpretable approaches for deep-brain activity~\citep{kovalev2022} and comparisons across classical and neural predictors~\citep{donoso2025strategies}. EEG representation learning spans BENDR~\citep{kostas2021}, BIOT~\citep{yang2023biot}, LaBraM~\citep{jiang2024labram}, REVE~\citep{elouahidi2025reve}, EEGPT~\citep{wang2024eegpt}, and CBraMod~\citep{wang2025cbramod}. These encoders provide learned EEG representations for downstream prediction.

\paragraph{Unified and spatially resolved synthesis.}
UniEFS~\citep{li2026uniefs} also predicts all regions with a single model, adding a pretrained fMRI decoder and prompt tokens that encode subject and dataset metadata. The volumetric and surface methods in Section~\ref{sec:related} preserve spatial detail that parcellation averages out, but they require voxel- or vertex-level fMRI for training, which the public NeuroBOLT release does not include (Appendix~\ref{app:datasets}).

\paragraph{Sources for conditional generation.}
Condition-specific anchors~\citep{issachar2025conditional} and Gaussian-process sources~\citep{kollovieh2025tsflow} show that informative source distributions are part of a broader generative-modeling design space. Flow matching can transport fixed Gaussian sources as well~\citep{lipman2023,tong2024}. BOLDFlow studies an EEG-conditioned Gaussian source, auxiliary moment-oriented supervision, and output readouts in a connectivity-recovery setting. Its ablations quantify the benefit of this configuration across the compared source and velocity designs.

\paragraph{Uncertainty interpretation.}
Predictive uncertainty is often discussed in terms of aleatoric and epistemic contributions~\citep{kendall2017uncertainty}. Heteroscedastic training can couple mean and variance estimation~\citep{seitzer2022,stirn2023faithful}; $\beta$-NLL changes the weighting of those estimating equations. BOLDFlow's terminal ensemble spread is additionally affected by learned transport, finite paired data, and aggregation. We evaluate the resulting predictive spread through coverage, error ranking, and uncertainty-based edge selection.

\section{Broader Impact and Limitations}
\label{app:impact}

BOLDFlow addresses a methodological question: how well EEG can support recovery of a measured-fMRI connectome under paired-data supervision. Such prediction may eventually aid studies where repeated scanning is difficult, but synthetic BOLD remains an inference about another measurement modality. The present results establish neither replacement of fMRI nor clinical decision support.

\paragraph{Acquisition-domain scope.}
Both datasets contain simultaneous, in-scanner EEG from healthy adults. Outside-scanner recordings change device response, reference, montage, artifacts, and potentially behavioral state; coordinate encoding and normalization do not remove these shifts. Separate training on two datasets demonstrates replication, while acquisition-domain transfer requires prospective validation with a frozen protocol and matched-state recordings.

\paragraph{Parcellation scope.}
All targets are DiFuMo component time series (Appendix~\ref{app:datasets}), and the granularity analysis in Table~\ref{tab:parcellation_degradation_full} covers this family only; other parcellations, such as Schaefer or AAL, remain to be tested. Voxel-level applications such as presurgical mapping require anatomical localization beyond what 26--30 scalp electrodes resolve and lie outside this scope.

\paragraph{Conditional information and biological interpretation.}
EEG does not uniquely determine BOLD. Residual covariance may include unobserved neural activity, neurovascular variability, physiological fluctuations, motion, scanner effects, and preprocessing. Pairing and displacement controls show statistical input dependence but cannot isolate all of these sources. A fixed-covariance control indicates that part of the learned covariance depends on the EEG input (Appendix~\ref{app:specificity}); nuisance-controlled replication would help determine which sources contribute to it.

\paragraph{Generated time series.}
Nonzero ensemble diversity, favorable FC, and recalibrated marginal intervals do not imply a calibrated BOLD process. The audit identifies compressed amplitudes, altered autocorrelation, and excess out-of-band power. Removing that excess leaves FC largely unchanged, but does not establish spectral, temporal, or physiological equivalence. The generated trajectories should be used within the evaluated connectivity-recovery scope.

\paragraph{Small cohorts and development selection.}
The 22- and 33-subject datasets remain small despite repeated scans and seeds. Subject-disjoint evaluation prevents direct subject overlap, but extensive development on fixed folds can still favor their validation structure. The fixed-configuration OpenNeuroSleep replication reduces dependence on one development setting; an independent, larger cohort would provide stronger confirmation. The seven-subject personalization experiment is exploratory, and its paired directions are not independent subjects.

\paragraph{Paired supervision and future validation.}
The decoder requires simultaneous paired EEG--fMRI during training; EEG-only pretraining does not remove this dependence. Pretraining a BOLD generative model on fMRI-only collections and using smaller paired sets for cross-modal alignment is a possible extension, not a demonstrated result. Task-state transfer, patient generalization, preservation of disease-related network effects, and outside-scanner use remain untested. Light adaptation on a few target-domain subjects, building on the cross-dataset test in Appendix~\ref{app:personalization}, is a natural next step. Clinical claims would require dedicated cohorts and prospective validation of those endpoints.

\paragraph{Potential misuse.}
Predicted connectomes must remain distinguishable from measured or causally identified networks. Uncertainty-based selection offers a limited quality-control signal within the evaluated distribution; it does not protect against arbitrary distribution shifts.

\paragraph{Interpretation of network and uncertainty results.}
The covariance identities concern the population conditional mean and the effective aggregated model output; they do not bound arbitrary deterministic predictors or guarantee monotone FC similarity under averaging. The source ablations change learned scale, supervision, and coupling together. Native spread is input-conditional predictive variation rather than an identifiable pure aleatoric component; scalar recalibration evaluates marginal interval coverage, not the full conditional distribution. Fingerprinting between predicted scan halves can include session and model-fold signatures. Personalization exposes the adaptation-session connectome, so its improvement does not isolate the contribution of the test-session EEG. The 512-component atlas specifies output granularity, not 512 independently resolved neural sources; community recovery and edge selection were evaluated at the stated graph density and retention fraction.

\end{document}